%% file: manuscript_aidar2026_arxiv.tex
\pdfoutput=1
\documentclass{article}
\PassOptionsToPackage{numbers,sort&compress}{natbib}
\usepackage[dblblindworkshop,final]{neurips_2026}
\workshoptitle{AIDaR: AI Data Readiness for Scientific Discovery}
\usepackage[utf8]{inputenc}
\usepackage[T1]{fontenc}
\usepackage{courier}
\usepackage{etoolbox}
\usepackage{amsmath,amssymb,amsfonts}
\usepackage{graphicx}
\usepackage{booktabs,array,longtable,tabularx,makecell}
\usepackage{enumitem}
\usepackage{listings}
\usepackage{nicefrac}
\usepackage{microtype}
\usepackage{xcolor}
\usepackage{url}
\usepackage{hyperref}
\usepackage{chngcntr}
\usepackage{placeins}
\usepackage{float}
\usepackage{calc}
\hypersetup{hidelinks,pdftitle={Biomedical AI Agent Efficiency: Benchmarking and Improvement with TraceCoach},pdfauthor={Zheren Zhu, Kento Tokuyama, Alisha Saboowala, Jiaqi Hu, Yogesh Pandit, and Jin Liu}}
\AtBeginEnvironment{longtable}{\footnotesize\setlength{\tabcolsep}{3pt}}

\DeclareUnicodeCharacter{2212}{\ensuremath{-}}
\DeclareUnicodeCharacter{2020}{\textdagger}
\DeclareUnicodeCharacter{2021}{\textdaggerdbl}

\title{Biomedical AI Agent Efficiency: Benchmarking and Improvement with TraceCoach}
\author{%
  \textbf{Zheren Zhu}$^{1,2,3}$ \quad
  \textbf{Kento Tokuyama}$^{1,4}$ \quad
  \textbf{Alisha Saboowala}$^{1}$ \\
  \textbf{Jiaqi Hu}$^{1}$ \quad
  \textbf{Yogesh Pandit}$^{1}$ \quad
  \textbf{Jin Liu}$^{1}$\textsuperscript{\textdagger} \\
  {\normalfont $^{1}$ Genentech, South San Francisco, CA} \\
  {\normalfont $^{2}$ Radiology and Biomedical Imaging, UCSF, San Francisco, CA} \\
  {\normalfont $^{3}$ Bioengineering, UC Berkeley, Berkeley, CA} \\
  {\normalfont $^{4}$ Chugai Pharmaceutical Co., Ltd., Tokyo, Japan}
}

\begin{document}
\maketitle
\begingroup
\renewcommand{\thefootnote}{\fnsymbol{footnote}}
\footnotetext[2]{Correspondence to: Jin Liu (liuj303@gene.com).}
\endgroup
\begin{abstract}
Biomedical AI agents solve research tasks through iterative reasoning,
retrieval, tool use, and code execution, yet evaluation typically
emphasizes final-answer accuracy rather than end-to-end resource use. We
instrument the open-source Biomni framework and serialize visible
trajectories as normalized, step-aligned traces of outcomes, tokens,
rounds, model-call and execution time, and tool activity. We benchmark
four reasoning-model conditions on Biomni Eval1-100 and
CompBioBench-100. Eval1 accuracy ranges from 62\% to 68\% despite a
17-fold difference in mean main-model tokens, while CompBioBench shows
wider variation in accuracy (39--78\%), completion, and long-running
execution. Trace analysis further shows that costly and incomplete
trajectories account for a disproportionate share of resource use and
differ in their execution mechanisms across task regimes. We also
introduce TraceCoach, which derives reusable efficiency guidance from
paired development traces for a frozen target model. TraceCoach shows
the clearest resource reductions on Eval1-100, where it reduced
main-model tokens by 31.8\% with essentially unchanged accuracy (62\%
to 63\%); on held-out CompBioBench, resource-use changes were favorable
in point estimate but most intervals included zero, and accuracy
differences in both evaluations were within statistical uncertainty. These results support
trajectory-level resource accounting as a framework for evaluating and
improving biomedical AI agent efficiency.
\end{abstract}

\hypertarget{introduction}{%
\section{Introduction}\label{introduction}}

Large language model (LLM) agents extend biomedical AI from isolated question answering to executable research workflows that retrieve scientific evidence \citep{landrum2018clinvar,ochoa2021opentargets}, inspect files, invoke specialized tools \citep{wolf2018scanpy,liu2022auto3d}, generate and execute code, and revise their approach from intermediate observations. These operations are interdependent: identifiers may require reconciliation before data integration, and computational outputs must be interpreted against the original question. Recent biomedical agents combine these capabilities in iterative workflows \citep{roohani2025biodiscoveryagent,huang2026biomni}.

Such trajectories can accumulate substantial cost through repeated model interactions, expanding context, helper and tool calls, long-running execution, and incomplete runs. Systems with similar accuracy may therefore differ substantially in cost and reliability. In a recent clinical evaluation, generalist agents achieved modest accuracy gains over standalone LLMs while using more than ten times as many tokens and twice the latency \citep{liu2026clinicalagents}. This motivates a broader evaluation of biomedical agent efficiency across the full reasoning--execution workflow.

We study end-to-end biomedical-agent efficiency in a controlled setting based on the open-source \textbf{Biomni} agent framework \citep{huang2026biomni}. We benchmark four reasoning-model conditions across two complementary 100-question task regimes: Biomni Eval1-100 and CompBioBench \citep{nair2026compbiobench}. We also introduce TraceCoach, which analyzes paired agent trajectories and synthesizes skill guidance to improve agent efficiency while keeping the reasoning model frozen. Our contributions are:
\begin{enumerate}
\item We develop an instrumented evaluation pipeline and a normalized, step-aligned trace representation that jointly capture biomedical-agent outcomes and end-to-end resource use.
\item Based on this framework, we benchmark four reasoning-model conditions across two biomedical task regimes and analyze cross-model resource profiles, costly execution mechanisms, and the resource burden of incomplete runs.
\item We present TraceCoach to improve agent-system efficiency and evaluate its efficiency--accuracy trade-off on a target reasoning model both in-distribution and across benchmarks.
\end{enumerate}

\hypertarget{related-work}{%
\section{Related Work}\label{related-work}}

\hypertarget{biomedical-agents-and-workflow-level-evaluation}{%
\subsection{Biomedical agents and workflow-level evaluation}\label{biomedical-agents-and-workflow-level-evaluation}}

Biomedical agents increasingly combine language-model reasoning with domain data and executable actions. Biomni provides a general-purpose environment spanning biomedical tools, databases, software, and code execution \citep{huang2026biomni}. BioDiscoveryAgent couples literature search, dataset analysis, and critic feedback to design genetic perturbation experiments \citep{roohani2025biodiscoveryagent}, while BioManus organizes heterogeneous capabilities as an MCP-native graph and retrieves task-specific subgraphs for planning \citep{chen2026biomanus}. Together, these systems move biomedical AI from static question answering toward iterative evidence acquisition and executable analysis. In this study, we use Biomni as a common biomedical-agent framework, holding its orchestration, tools, and execution workflow constant across reasoning-model conditions.

Scientific-agent benchmarks have evolved in parallel. BixBench evaluates open-ended bioinformatics analyses requiring data exploration, code execution, and interpretation \citep{mitchener2025bixbench}. CompBioBench provides 100 verifiable computational-biology tasks that retain multi-step reasoning, external resources, and bespoke code \citep{nair2026compbiobench}. Beyond biomedicine, ScienceAgentBench evaluates generated programs, execution results, and costs across published scientific workflows \citep{chen2025scienceagentbench}. We pair Biomni's native Eval1 tasks with CompBioBench to examine efficiency across complementary regimes of structured biomedical reasoning and longer executable workflows.

End-to-end efficiency has received less attention in biomedical-agent evaluation. Outside biomedicine, Kapoor et al.~argue that a narrow focus on accuracy favors needlessly costly agents and that cost should be optimized jointly with accuracy \citep{kapoor2024agents}. Liu et al.~compared generalist agents with standalone LLMs on diagnostic dialogue, medical question answering, and multimodal clinical tasks, finding modest accuracy gains alongside substantially greater token use and latency \citep{liu2026clinicalagents}. Their study quantifies system-level accuracy, tokens, latency, tool use, and workflow complexity. However, aggregate measurements do not localize model and execution costs within individual trajectory steps or reveal where resource use and failures accumulate across multi-round reasoning and execution workflows.

\hypertarget{agent-trajectories-and-trace-derived-guidance}{%
\subsection{Agent trajectories and trace-derived guidance}\label{agent-trajectories-and-trace-derived-guidance}}

General-purpose agent research established the foundations for trajectory-based interaction and reuse. ReAct interleaves reasoning, actions, and observations \citep{yao2023react}. Reflexion stores verbal feedback from prior trials \citep{shinn2023reflexion}, Voyager builds an executable skill library from successful interactions \citep{wang2023voyager}, and ExpeL extracts reusable natural-language insights across experiences without model weight updates \citep{zhao2024expel}.

Scientific-agent methods adapt trajectory-based learning to domain knowledge and executable workflows. SkillFoundry compiles repositories, documentation, APIs, and papers into validated executable skills \citep{shen2026skillfoundry}, while ATHENA-R1 optimizes biomedical treatment-reasoning policies through supervised learning and reinforcement learning \citep{gao2026athena}. Process-Reward Tactic Evolution (PRTE) uses process-level feedback to distill successful and failed Galaxy workflow rollouts into reusable procedural tactics for workflow construction and repair \citep{yang2026prte}. These methods obtain reusable capabilities from external scientific resources, policy optimization, or rollouts within a specialized workflow platform. Their primary focus, however, is task success, domain-skill acquisition, or workflow repair rather than step-level resource attribution and controlled comparison of model trajectories across heterogeneous biomedical tasks.

\hypertarget{methods}{%
\section{Methods}\label{methods}}

\begin{figure}[t]
\centering
\includegraphics[width=\textwidth,trim=0 75bp 0 12bp,clip]{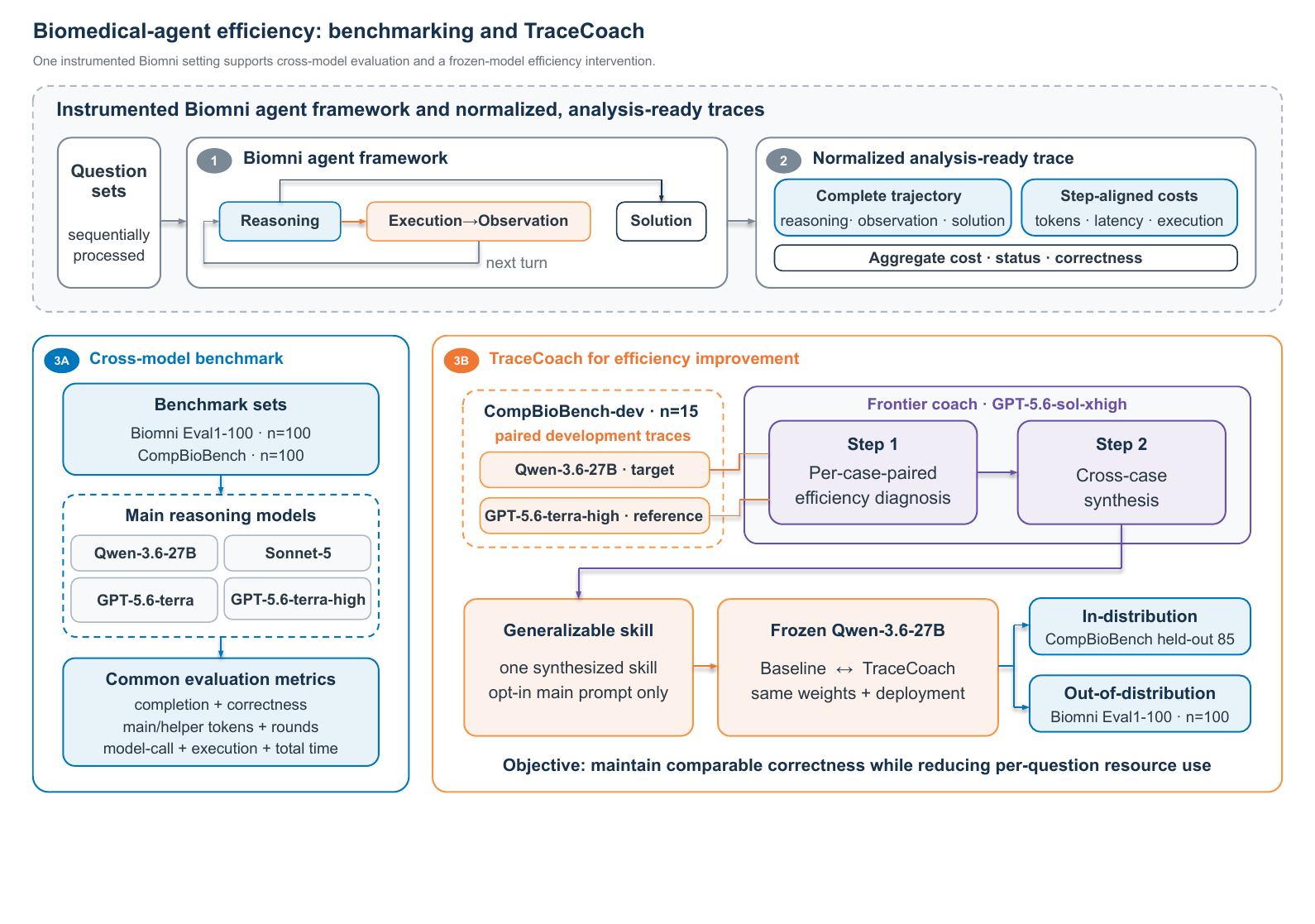}
\caption{Biomedical-agent efficiency benchmarking and TraceCoach. (1) The Biomni A1 framework provides a common reasoning--execution--observation loop. (2) Instrumentation converts messages, actions, observations, and resource records into normalized, analysis-ready traces with step-aligned costs and a question-level outcome. This representation supports (3A) cross-model benchmarking and (3B) TraceCoach, which synthesizes guidance from paired development traces for evaluation on held-out in-distribution and cross-benchmark tasks.}
\label{fig:study-overview}
\vspace{0.28em}
\end{figure}

\hypertarget{biomni-framework-and-benchmark-design}{%
\subsection{Biomni framework and benchmark design}\label{biomni-framework-and-benchmark-design}}

We used the open-source Biomni A1 \citep{huang2026biomni} agent as a uniform framework. Biomni connects a configurable language model to biomedical tools, databases, software, and an interactive coding environment, allowing the reasoning model to vary while orchestration and action interfaces remain fixed. As shown in Figure 1(1), Biomni A1 alternates reasoning with executable Python, R, Bash, or Biomni-tool actions and returns each observation to the model until a final solution. We therefore evaluate complete trajectories rather than isolated responses.

We constructed two evaluation populations shared across all model conditions. \textbf{Biomni Eval1-100} contains 100 questions randomly sampled from Biomni Eval1, with 10 questions from each of its 10 task families. It emphasizes biomedical reasoning and retrieval over structured scientific resources. \textbf{CompBioBench} comprises all 100 benchmark questions and includes longer computational-biology workflows involving benchmark-provided files, custom code, command-line programs, database queries, and external resources. The two populations therefore represent complementary agent workloads: relatively structured biomedical tasks and more open-ended computational workflows. We additionally defined the populations used to develop and evaluate the efficiency improvement method. CompBioBench questions were grouped into task families by removing the terminal question-number suffix from each identifier. A random sample of 15 questions, with at most one question per family, served as the method development set. The remaining 85 questions formed the held-out in-distribution evaluation set. Biomni Eval1-100 was not used for method development and served as the out-of-distribution, cross-benchmark evaluation set (Figure 1(3B)). Appendix A reports the exact task-family composition and the 15 development-question identifiers.

The cross-model benchmark in Figure 1(3A) evaluated four configurations of the Biomni agent's main reasoning model: Qwen-3.6-27B \citep{qwen2026qwen36}, Sonnet-5 \citep{anthropic2026systemcards} at its default reasoning effort, and GPT-5.6-terra \citep{openai2026models} at default and high reasoning effort. These configurations share the same Biomni agent interface and evaluation endpoints; their deployment-specific settings are described in Section 3.4.

\hypertarget{analysis-ready-traces-and-derived-efficiency-metrics}{%
\subsection{Analysis-ready trace representation and efficiency metrics}\label{analysis-ready-traces-and-derived-efficiency-metrics}}

A Biomni run begins with a mandatory tool-selection round and then proceeds through agent rounds. Each agent round contains a main-model reasoning step that produces either an executable action or a final solution. When an executable action is produced, the subsequent execution step returns an execution observation before the next round. We serialize each visible run into a normalized trace that preserves this sequence and aligns each reasoning and execution step with its measured resource use (Figure 1(2)).

Each trace is keyed by question identifier and contains the ordered trajectory, step-level costs, and final outcome. Reasoning-step records include main-model input and output tokens and call latency; execution-step records include wall time and observed Biomni-tool, database-helper, HTTP, and subprocess activity. Some Biomni tools invoke a secondary LLM-based database helper, whose calls and tokens are recorded separately. HTTP and subprocess durations are nested within, not added to, execution wall time. Records use a common machine-readable JSON structure with required fields for task identity, trajectory, outcome, and cost, plus optional execution telemetry. Appendix B.1 defines the fields, units, treatment of zero and absent values, and provides a shortened example.

Question-level metrics are computed directly from these aligned records. We report completion and correctness together with six resource measures. Main-model tokens include input and output tokens from tool selection and all subsequent main-model calls, including provider-reported cached input; database-helper tokens are reported separately. Total rounds count the initial tool-selection round and subsequent agent rounds. Model-call time sums main-model call latencies, execution time sums execution-step wall times, and total time is their sum. Non-complete runs retain resources consumed before termination. Cross-model token and model-call-time comparisons are descriptive because tokenization and inference deployments differ; paired TraceCoach comparisons keep the target-model configuration fixed.

\hypertarget{tracecoach}{%
\subsection{TraceCoach}\label{tracecoach}}

Building on the normalized, analysis-ready trace representation, TraceCoach derives reusable execution guidance from paired trajectories for the same question (Figure 1(3B)). We used GPT-5.6-sol \citep{openai2026models} with xhigh reasoning effort as the frontier coach. For each of the 15 CompBioBench development questions, we paired the Qwen-3.6-27B target trace with the corresponding GPT-5.6-terra-high reference trace. Each pair contained the question-level outcomes and step-aligned trajectory records defined in Section 3.2. Holding the task requirements constant allowed differences in strategy and resource use to be interpreted alongside correctness. The coach processed these pairs in two stages.

First, the coach analyzed each pair independently, comparing answer quality, reasoning choices, execution actions, and resource use. It identified inefficient or failure-prone steps and described how the trajectory could be improved when supported by the observed evidence. The objective was to maintain comparable aggregate correctness while reducing per-question resource use; the prompt neither required every task to become correct nor prescribed a specific optimization such as early stopping. Second, the same coach synthesized the 15 case-level analyses into a single generalizable skill. It retained only recurring, cross-case recommendations for planning, data inspection, execution, observation handling, loop control, and answer finalization, while excluding question-specific answers and procedures. This two-stage design separated detailed, case-grounded diagnosis from cross-case abstraction. Descriptive results for the 15 seen development questions are reported in Appendix C. Appendices B.2--B.3 show condensed analysis and prompt/schema examples, and Appendix D reproduces the complete synthesized skill.

For the TraceCoach evaluation, the synthesized skill was appended to the main reasoning prompt of the frozen target model. The model weights, deployment, tool-selection, database helper, and runtime settings were unchanged. The skill's prompt overhead is included in the reported token totals. The baseline used the same configuration without the skill. We evaluated TraceCoach on held-out in-distribution CompBioBench (n=85) and the out-of-distribution Biomni Eval1-100 (n=100).

\hypertarget{experimental-and-evaluation-protocol}{%
\subsection{Experimental and evaluation protocol}\label{experimental-and-evaluation-protocol}}

All benchmark and TraceCoach conditions used the same question runner, instrumentation, fixed agent-execution environment, and termination rules. Questions were processed sequentially in isolated workspaces on one fixed execution node, while main- and helper-model inference was hosted on separate, network-accessed deployments. Biomni Eval1 used the official commercial-mode environment and native prompts without additional local data. CompBioBench retained its native prompts, provided files, and runner-defined workspaces while using Biomni as the agent framework. Runs were capped at 120 min per question, 30 min per individual execution, and 500 steps of agent-graph iterations, with memory-safety termination when available host RAM fell below 8 GB. Reaching the question wall time was recorded as a timeout; iteration- or memory-limit termination was recorded as a run error. Hardware and model-service routes are detailed in Appendix E.

Because benchmark-native prompts and model-specific output conventions can produce semantically equivalent answers in different formats, we combined deterministic benchmark scoring with manually reviewed LLM judging. Errors and timeouts were scored incorrect. Completed outputs were first evaluated by benchmark-native rules; unresolved predictions were assessed by a prompt-aware Opus-4.8 judge \citep{anthropic2026systemcards}, and every LLM-judged case was manually reviewed against the question, response, and reference answer. Table F1 summarizes the scoring routes. For statistical analysis, accuracy is reported with Wilson 95\% confidence intervals (CIs) \citep{wilson1927}. Mean resource measures use question-level percentile-bootstrap CIs (B=20,000); for TraceCoach, matched baseline--intervention questions were resampled together, with accuracy effects reported as percentage-point differences and resource effects as relative changes in arithmetic means. Because each question was run once per condition, these intervals reflect question-sampling uncertainty only and do not capture run-to-run variability of the agent, which can be substantial for LLM agents. The codebase for efficiency benchmarking, trace normalization, and analysis, together with release-eligible normalized Biomni Eval1-100 traces, will be released on GitHub; software and benchmark licenses are summarized in Appendix~\ref{app:licenses}.

\FloatBarrier
\hypertarget{results-and-trace-analysis}{%
\section{Results and Trace Analysis}\label{results-and-trace-analysis}}

\hypertarget{cross-model-benchmarking}{%
\subsection{Cross-model benchmarking}\label{cross-model-benchmarking}}

\begin{table}[H]
\centering
\caption{Cross-model baseline results. Values are point estimates [95\% CIs]. Accuracy uses Wilson intervals; resource means use question-level bootstrap intervals ($B=20{,}000$). Best value per comparable column is bold.}
\label{tab:cross-model}
\vspace{-0.35em}
\begingroup
\scriptsize
\setlength{\tabcolsep}{2.35pt}
\renewcommand{\arraystretch}{1.00}
\resizebox{\textwidth}{!}{%
\begin{tabular}{@{}lcccccccc@{}}
\toprule
Condition & \makecell{Completion\\(C/E/T)} & \makecell{Accuracy\\(\%)} &
\makecell{Main\\tok/q} & \makecell{DB helper\\tok/q} & \makecell{Rounds/q} &
\makecell{Model-call\\min/q} & \makecell{Execute\\min/q} & \makecell{Total\\min/q} \\
\midrule
\multicolumn{9}{l}{\textit{(a) Biomni Eval1-100, n=100}} \\
Qwen-3.6-27B & 100/0/0 & \makecell{62.0\\{\scriptsize [52.2, 70.9]}} & \makecell{636.23K\\{\scriptsize [450.74K, 860.80K]}} & \makecell{86.55K\\{\scriptsize [54.08K, 126.31K]}} & \makecell{27.03\\{\scriptsize [21.68, 33.39]}} & \makecell{8.36\\{\scriptsize [6.96, 9.93]}} & \makecell{2.60\\{\scriptsize [1.69, 3.88]}} & \makecell{10.96\\{\scriptsize [9.04, 13.10]}} \\
Sonnet-5 default & 100/0/0 & \textbf{\makecell{68.0\\{\scriptsize [58.3, 76.3]}}} & \makecell{582.94K\\{\scriptsize [202.48K, 1.22M]}} & \makecell{91.46K\\{\scriptsize [54.06K, 137.18K]}} & \makecell{15.16\\{\scriptsize [10.46, 21.60]}} & \makecell{1.59\\{\scriptsize [1.07, 2.32]}} & \makecell{1.70\\{\scriptsize [0.84, 2.98]}} & \makecell{3.29\\{\scriptsize [2.02, 4.99]}} \\
GPT-5.6-terra default & 100/0/0 & \makecell{62.0\\{\scriptsize [52.2, 70.9]}} & \textbf{\makecell{37.37K\\{\scriptsize [33.37K, 41.69K]}}} & \textbf{\makecell{17.25K\\{\scriptsize [10.13K, 25.49K]}}} & \textbf{\makecell{4.25\\{\scriptsize [3.87, 4.65]}}} & \textbf{\makecell{0.35\\{\scriptsize [0.30, 0.39]}}} & \textbf{\makecell{0.80\\{\scriptsize [0.46, 1.21]}}} & \textbf{\makecell{1.15\\{\scriptsize [0.79, 1.57]}}} \\
GPT-5.6-terra high & 100/0/0 & \makecell{66.0\\{\scriptsize [56.3, 74.5]}} & \makecell{52.43K\\{\scriptsize [45.67K, 59.59K]}} & \makecell{22.17K\\{\scriptsize [13.19K, 33.11K]}} & \makecell{4.99\\{\scriptsize [4.55, 5.45]}} & \makecell{0.59\\{\scriptsize [0.51, 0.69]}} & \makecell{1.22\\{\scriptsize [0.66, 2.02]}} & \makecell{1.82\\{\scriptsize [1.22, 2.63]}} \\
\addlinespace[2pt]\midrule\addlinespace[2pt]
\multicolumn{9}{l}{\textit{(b) CompBioBench, n=100}} \\
Qwen-3.6-27B & 85/2/13 & \makecell{39.0\\{\scriptsize [30.0, 48.8]}} & \makecell{1.20M\\{\scriptsize [860.77K, 1.61M]}} & \makecell{88.12K\\{\scriptsize [7.81K, 237.51K]}} & \makecell{45.55\\{\scriptsize [37.95, 53.98]}} & \makecell{17.56\\{\scriptsize [14.31, 21.01]}} & \makecell{21.37\\{\scriptsize [15.08, 28.15]}} & \makecell{38.93\\{\scriptsize [31.33, 46.93]}} \\
Sonnet-5 default & 97/1/2 & \makecell{74.0\\{\scriptsize [64.6, 81.6]}} & \makecell{1.54M\\{\scriptsize [1.01M, 2.16M]}} & \makecell{5.13K\\{\scriptsize [2.53K, 8.43K]}} & \makecell{42.98\\{\scriptsize [35.33, 51.29]}} & \makecell{5.84\\{\scriptsize [3.96, 8.35]}} & \makecell{11.07\\{\scriptsize [7.01, 15.63]}} & \makecell{16.91\\{\scriptsize [12.15, 22.26]}} \\
GPT-5.6-terra default & 99/0/1 & \makecell{68.0\\{\scriptsize [58.3, 76.3]}} & \textbf{\makecell{196.13K\\{\scriptsize [117.07K, 319.80K]}}} & \makecell{6.88K\\{\scriptsize [1.34K, 13.99K]}} & \textbf{\makecell{10.92\\{\scriptsize [9.44, 12.64]}}} & \textbf{\makecell{1.38\\{\scriptsize [1.11, 1.70]}}} & \textbf{\makecell{6.86\\{\scriptsize [3.98, 10.38]}}} & \textbf{\makecell{8.24\\{\scriptsize [5.24, 11.87]}}} \\
GPT-5.6-terra high & 99/0/1 & \textbf{\makecell{78.0\\{\scriptsize [68.9, 85.0]}}} & \makecell{520.62K\\{\scriptsize [201.92K, 1.07M]}} & \textbf{\makecell{2.33K\\{\scriptsize [946, 3.98K]}}} & \makecell{13.68\\{\scriptsize [11.21, 16.84]}} & \makecell{2.87\\{\scriptsize [2.16, 3.80]}} & \makecell{9.11\\{\scriptsize [5.72, 13.22]}} & \makecell{11.99\\{\scriptsize [8.07, 16.65]}} \\
\bottomrule
\end{tabular}}
\endgroup
\vspace{-0.45em}
\begin{minipage}{\textwidth}\scriptsize Completion is complete/error/timeout (C/E/T).\end{minipage}
\end{table}

Table 1 reports the cross-model benchmarking results. All four models completed Eval1-100 with similar accuracy (62--68\%) but substantially different resource use. GPT-5.6-terra matched Qwen-3.6-27B at 62\% accuracy while using 37.37K versus 636.23K main-model tokens (17-fold), 4.25 versus 27.03 agent rounds, and 0.80 versus 2.60 execution minutes per question. GPT-5.6-terra high achieved 66\% accuracy with 52.43K main tokens and 1.22 execution minutes, whereas Sonnet-5 achieved 68\% with 582.94K tokens and 1.70 min. The GPT configurations also used fewer DB-helper tokens (17.25--22.17K) than Qwen and Sonnet-5 (86.55--91.46K).

CompBioBench widened these differences. GPT-5.6-terra high, Sonnet-5, and GPT-5.6-terra default achieved 78\%, 74\%, and 68\% accuracy, whereas Qwen achieved 39\% and completed 85 of 100 questions, compared with 97--99 for the other configurations. GPT-5.6-terra default remained the lowest-resource baseline (196.13K main tokens, 10.92 rounds, and 6.86 execution minutes per question); Sonnet-5 used the most main-model tokens (1.54M), while Qwen used 1.20M tokens, 45.55 rounds, and 21.37 execution min per question. Greater resource use therefore did not imply higher accuracy. In this setup, the GPT configurations showed the strongest accuracy--efficiency trade-offs across both benchmarks, while Qwen's resource use and non-completion rate increased markedly on the more demanding CompBioBench tasks. These cross-model resource differences are descriptive: the models differ in tokenizer, reasoning setting (Qwen was served with thinking mode disabled; GPT default and high denote provider reasoning-effort levels), and serving infrastructure (Section 3.2 and Appendix E).

\hypertarget{long-execution-mechanisms}{%
\subsection{Long-execution mechanisms}\label{long-execution-mechanisms}}

\begin{figure}[H]
\centering
\includegraphics[width=0.84\textwidth]{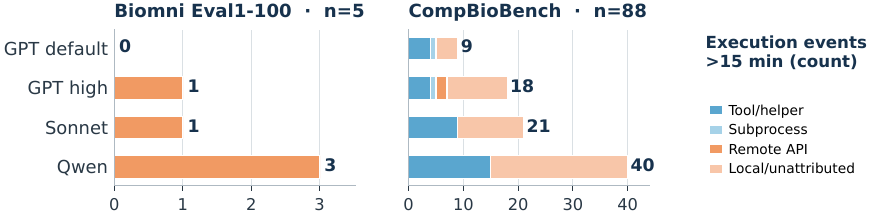}
\caption{Execution events longer than 15 min, stratified by model and benchmark. Remote API- and subprocess-dominated events contain recorded activity covering at least 50\% of execution-step wall time; tool/helper-associated events contain corresponding activity without a dominant timed API or subprocess; the remainder are local/unattributed.}
\label{fig:long-execution}
\end{figure}

Across the eight benchmark conditions, 93 execution steps exceeded 15 min of execution wall time; we refer to these as long execution events (Figure 2). We assigned each event to one of four mutually exclusive contexts. Remote API- or subprocess-dominated events contained activity covering at least half of the execution-step wall time. Events involving Biomni-tool or database-helper activity but no dominant timed API or subprocess were classified as tool/helper-associated. All remaining events were classified as local/unattributed execution.

Only five long events occurred on Eval1-100, all dominated by EBI GWAS Catalog API requests. CompBioBench contributed 88: 52 (59.1\%) were local/unattributed and 32 (36.4\%) were Biomni tool/helper-associated, whereas only two each were remote API- and subprocess-dominated. Tool/helper-associated events were largely sequence analyses (29/32 included the Biomni blast\_sequence tool); the two subprocess-dominated events were Caper-managed WDL/Cromwell workflows, while local/unattributed steps commonly involved local Python execution or file processing. Long execution was therefore rare and remote-retrieval-driven on structured Eval1-100, but shifted toward local computation and tool-mediated workflows on CompBioBench. Appendix G provides additional attribution detail.

\hypertarget{incomplete-run-mechanisms}{%
\subsection{Incomplete-run mechanisms}\label{incomplete-run-mechanisms}}

Only 20 of 400 CompBioBench baseline runs were incomplete (5.0\%; 17 timeouts and 3 errors), yet they consumed 18.0\% of main-model tokens and 28.9\% of total runtime. Trace review attributed 11 runs to reasoning/action non-convergence (nine reaching the 120-min wall time and two the iteration limit), eight to one prolonged execution or accumulated slow executions, and one to the low-memory safety cutoff. GPT-5.6-terra default and high each had one heavy-computation timeout; Sonnet-5 had three incomplete runs and Qwen had 15. Qwen thus accounted for 75\% of incompletions, while non-convergence and heavy computation explained 95\% of the failure set. Completion must therefore accompany mean cost: a small failure tail materially changes the system-level efficiency profile.

\hypertarget{tracecoach-evaluation}{%
\subsection{TraceCoach evaluation}\label{tracecoach-evaluation}}

Table 2 reports the disjoint evaluation populations; Appendix C gives descriptive results for the 15 coach-development questions. On held-out CompBioBench (n=85), completions increased from 72 to 75, and observed accuracy was 47.1\% versus 41.2\% (+5.9 pp, 95\% CI {[}−4.7, 15.3{]}). The 2.0\%, 5.2\%, and 7.6\% decreases in main-model tokens, reasoning rounds, and model-call time were modest. Database-helper tokens decreased by 22.0\% per question, the only held-out resource effect whose interval excluded zero; execution and total time decreased by 22.1\% and 15.8\%, but their intervals included zero. On Eval1-100, both conditions completed all questions and accuracy changed from 62.0\% to 63.0\% (+1.0 pp, {[}−6.0, 9.0{]}). TraceCoach reduced mean main tokens by 31.8\%, rounds by 21.3\%, and model-call time by 14.8\%, with intervals excluding zero; DB-helper tokens, execution time, and total time decreased by 18.9\%, 8.5\%, and 13.3\% per question, with intervals including zero. Neither accuracy difference is statistically resolved: the results show no detectable accuracy loss rather than preserved or improved accuracy, and no non-inferiority margin was prespecified.

\begin{table}[t]
\centering
\caption{Paired TraceCoach results. Values are point estimates [95\% CIs]. Accuracy CIs are Wilson; resource-mean CIs use question-level bootstrap, and $\Delta$ CIs use paired question-level bootstrap ($B=20{,}000$). $\Delta$ is TraceCoach minus baseline; best value per comparable column is bold.}
\label{tab:tracecoach-primary}
\vspace{-0.35em}
\begingroup
\scriptsize
\setlength{\tabcolsep}{2.35pt}
\renewcommand{\arraystretch}{1.00}
\resizebox{\textwidth}{!}{%
\begin{tabular}{@{}lcccccccc@{}}
\toprule
Condition & \makecell{Completion\\(C/E/T)} & \makecell{Accuracy\\(\%)} &
\makecell{Main\\tok/q} & \makecell{DB helper\\tok/q} & \makecell{Rounds/q} &
\makecell{Model-call\\min/q} & \makecell{Execute\\min/q} & \makecell{Total\\min/q} \\
\midrule
\multicolumn{9}{l}{\textit{(a) CompBioBench held-out in-distribution, n=85}} \\
Baseline & 72/1/12 & \makecell{41.2\\{\scriptsize [31.3, 51.8]}} & \makecell{1.14M\\{\scriptsize [825.84K, 1.55M]}} & \makecell{96.52K\\{\scriptsize [6.57K, 269.31K]}} & \makecell{45.29\\{\scriptsize [37.93, 53.48]}} & \makecell{17.15\\{\scriptsize [14.01, 20.60]}} & \makecell{22.21\\{\scriptsize [15.44, 29.68]}} & \makecell{39.36\\{\scriptsize [31.28, 48.04]}} \\
TraceCoach & 75/2/8 & \textbf{\makecell{47.1\\{\scriptsize [36.8, 57.6]}}} & \textbf{\makecell{1.12M\\{\scriptsize [848.25K, 1.41M]}}} & \textbf{\makecell{75.24K\\{\scriptsize [2.92K, 217.42K]}}} & \textbf{\makecell{42.92\\{\scriptsize [35.98, 50.29]}}} & \textbf{\makecell{15.85\\{\scriptsize [12.91, 18.95]}}} & \textbf{\makecell{17.31\\{\scriptsize [11.51, 23.87]}}} & \textbf{\makecell{33.16\\{\scriptsize [26.00, 40.86]}}} \\
$\Delta$ & +3 completed & \makecell{+5.9 pp\\{\scriptsize [$-$4.7, +15.3]}} & \makecell{$-$2.0\%\\{\scriptsize [$-$19.9, +19.9]}} & \makecell{$-$22.0\%\\{\scriptsize [$-$77.8, $-$16.0]}} & \makecell{$-$5.2\%\\{\scriptsize [$-$15.0, +4.7]}} & \makecell{$-$7.6\%\\{\scriptsize [$-$21.9, +8.5]}} & \makecell{$-$22.1\%\\{\scriptsize [$-$43.7, +3.3]}} & \makecell{$-$15.8\%\\{\scriptsize [$-$30.5, +0.8]}} \\
\addlinespace[2pt]\midrule\addlinespace[2pt]
\multicolumn{9}{l}{\textit{(b) Biomni Eval1-100, n=100}} \\
Baseline & 100/0/0 & \makecell{62.0\\{\scriptsize [52.2, 70.9]}} & \makecell{636.23K\\{\scriptsize [446.62K, 853.96K]}} & \makecell{86.55K\\{\scriptsize [53.67K, 126.12K]}} & \makecell{27.03\\{\scriptsize [21.61, 33.24]}} & \makecell{8.36\\{\scriptsize [6.95, 9.90]}} & \makecell{2.60\\{\scriptsize [1.68, 3.84]}} & \makecell{10.96\\{\scriptsize [9.02, 13.07]}} \\
TraceCoach & 100/0/0 & \textbf{\makecell{63.0\\{\scriptsize [53.2, 71.8]}}} & \textbf{\makecell{433.79K\\{\scriptsize [334.23K, 543.82K]}}} & \textbf{\makecell{70.21K\\{\scriptsize [44.19K, 101.41K]}}} & \textbf{\makecell{21.27\\{\scriptsize [18.10, 24.66]}}} & \textbf{\makecell{7.12\\{\scriptsize [6.01, 8.30]}}} & \textbf{\makecell{2.38\\{\scriptsize [1.58, 3.36]}}} & \textbf{\makecell{9.50\\{\scriptsize [7.79, 11.35]}}} \\
$\Delta$ &  & \makecell{+1.0 pp\\{\scriptsize [$-$6.0, +9.0]}} & \makecell{$-$31.8\%\\{\scriptsize [$-$48.3, $-$10.0]}} & \makecell{$-$18.9\%\\{\scriptsize [$-$48.2, +23.8]}} & \makecell{$-$21.3\%\\{\scriptsize [$-$34.5, $-$6.6]}} & \makecell{$-$14.8\%\\{\scriptsize [$-$26.1, $-$2.5]}} & \makecell{$-$8.5\%\\{\scriptsize [$-$43.9, +41.2]}} & \makecell{$-$13.3\%\\{\scriptsize [$-$27.2, +1.2]}} \\
\bottomrule
\end{tabular}}
\endgroup
\vspace{-0.45em}
\begin{minipage}{\textwidth}\scriptsize Completion is complete/error/timeout (C/E/T). Negative resource effects favor TraceCoach.\end{minipage}
\vspace{0.18em}
\end{table}

Figure 3 complements these mean effects by showing how resource use is distributed across questions. On Eval1-100, the clearest changes are model-side: TraceCoach shifts the main-model token and round distributions toward lower values, with lower P90 values indicating shorter high-cost tails, while the database-helper and execution-time distributions overlap more strongly. On held-out CompBioBench, the model-side distributions remain broad and substantially overlapping; the more pronounced changes appear in execution and total time, whose central mass and P90 values shift downward. The observed reductions therefore reflect different bottlenecks across the two workloads: model-side trajectories on Eval1-100 and execution-heavy trajectories on CompBioBench, and are particularly visible in the high-cost tails rather than as uniform reductions across every question. Appendix~\ref{generic-efficiency-skill-ablation} reports an ablation against a generic efficiency skill based only on the prespecified objective, without trajectory access. On held-out CompBioBench, TraceCoach reached 47.1\% accuracy versus 32.9\% for the generic skill (+14.1 pp, {[}+4.7, +23.5{]}) at similar resource use; on Eval1-100, it used less execution time (−54.1\%, {[}−68.2, −32.0{]}) and total time (−27.6\%, {[}−41.3, −10.0{]}) at similar accuracy. Because the generic skill also fell below baseline accuracy on CompBioBench (32.9\% vs.\ 41.2\%) and had eight run errors, this comparison shows that the TraceCoach gains are not reproduced by an objective-only instruction, not that TraceCoach outperforms carefully engineered guidance. Appendix~\ref{exploratory-transfer-to-sonnet-5} reports exploratory transfer of the Qwen-targeted TraceCoach skill to Sonnet-5.

\begin{figure}[H]
\centering
\includegraphics[width=0.95\textwidth,trim=0 8pt 0 0,clip]{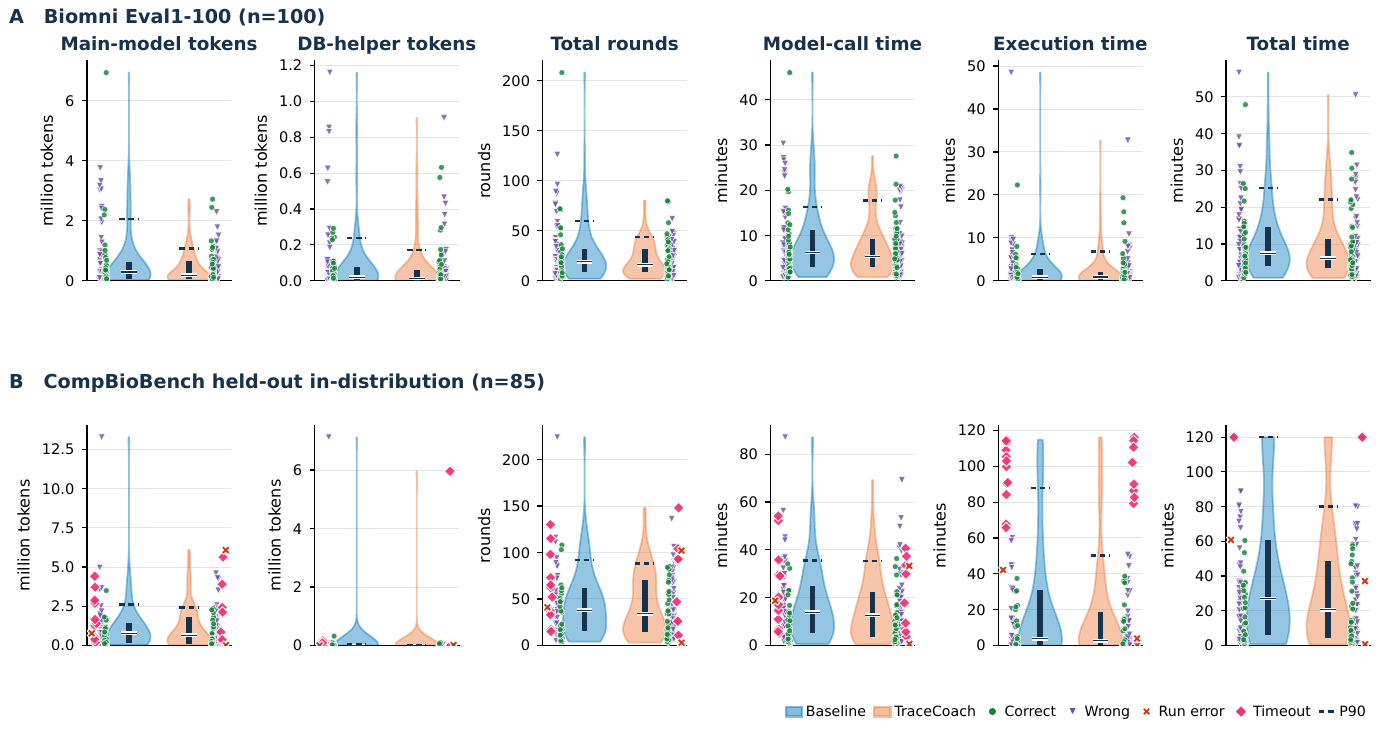}
\caption{Raw per-question resource distributions for Qwen baseline and TraceCoach. Violin bodies show the distributions; dark bars denote the interquartile range, white ticks the median, and dashed ticks the 90th percentile (P90). Points encode each run's outcome.}
\label{fig:resource-distributions}
\end{figure}

\hypertarget{discussion-and-conclusion}{%
\section{Discussion and Conclusion}\label{discussion-and-conclusion}}

\hypertarget{biomedical-agent-efficiency-is-an-end-to-end-systems-property}{%
\subsection{Biomedical-agent efficiency is an end-to-end systems property}\label{biomedical-agent-efficiency-is-an-end-to-end-systems-property}}

Improving biomedical-agent efficiency can lower computational and service costs, broaden access to repeated research analyses, and reduce per-task resource use. However, lower per-task costs may increase aggregate demand, while reliance on proprietary model or data services can limit who benefits; these considerations motivate end-to-end resource accounting.

Our results show that biomedical agents with similar answer accuracy can still differ substantially in resource use. On Eval1, all four configurations completed every question with accuracy between 62\% and 68\%, while mean main-model token use differed by 17-fold. CompBioBench showed larger differences in completion, accuracy, and resource use, and greater resource consumption did not imply higher accuracy. These findings support evaluating the complete reasoning--execution trajectory, including model and helper calls, tool and code execution, and terminal behavior. This systems view is especially relevant to biomedical tasks, where database retrieval, external services, and local computation can shift the bottleneck away from model inference. The contrast between Eval1 and CompBioBench shows that efficiency constraints depend on workload complexity, while incomplete runs can consume disproportionate resources. Biomedical-agent evaluation should therefore report completion and correctness alongside separate model-side and execution-side costs, including resources consumed before failure.

\hypertarget{analysis-ready-traces-support-workflow-level-analysis}{%
\subsection{Analysis-ready traces support workflow-level analysis}\label{analysis-ready-traces-support-workflow-level-analysis}}

Evaluating the complete agent workflow requires data that connect final outcomes with the intermediate actions and resource costs that produced them. Our normalized, step-aligned traces associate the final outcome with the ordered reasoning and execution steps and their corresponding model, helper, and execution costs. This structure supports bottleneck and failure localization, cross-condition analysis, and auditing of how evidence was acquired and transformed. Although it cannot guarantee exact replay when external data, services, or software environments change, it preserves the operational provenance needed to inspect agent behavior. In data-readiness terms, these traces are analysis-ready records: one schema-versioned document per question, with step-level linkage, explicit markers for content that could not be recovered from interrupted runs, and a collection manifest linking each condition to its source run and finalized correctness labels. Beyond evaluation, the same representation could support prompt refinement, supervised fine-tuning on efficient trajectories, or reinforcement-learning objectives that combine outcome-level correctness with step-level resource signals.

\hypertarget{tracecoach-provides-a-lightweight-efficiency-intervention}{%
\subsection{TraceCoach provides a lightweight efficiency intervention}\label{tracecoach-provides-a-lightweight-efficiency-intervention}}

TraceCoach demonstrates how analysis-ready traces can support a lightweight intervention when model weights are fixed or inaccessible. Rather than encoding task answers, the synthesized skill captures recurring practices for planning, evidence handling, loop control, and finalization. Its effects differed across the two evaluations, consistent with general workflow guidance rather than a fixed task recipe. Trace-derived guidance should therefore be developed from diverse trajectories and evaluated on disjoint tasks, with model-side and execution-side outcomes reported separately.

\hypertarget{limitations-and-future-directions}{%
\subsection{Limitations and future directions}\label{limitations-and-future-directions}}

Several limitations apply. We evaluated one agent framework, two benchmark populations, and one run per question and condition, so we do not measure run-to-run variation or establish generality beyond these settings; accuracy differences of a few percentage points and per-question paired differences may lie within run-to-run variability, and separating intervention effects from agent stochasticity requires repeated runs. Eval1-100 samples 10 questions from each task family and may not fully represent the complete Eval1 benchmark. Cross-model token and latency comparisons also reflect different tokenizers, reasoning settings, and deployments, while visible telemetry cannot attribute every local execution.

TraceCoach was developed from 15 cases, one from each of 15 derived task families, using one coach and one model pair; we did not vary the coach, the reference model, or the development-set size, and the Sonnet-5 transfer in Appendix~\ref{exploratory-transfer-to-sonnet-5} is an exploratory check rather than evidence of general transfer. Although the coach compares both trajectories rather than treating either one as uniformly better, our experiments used models with clear aggregate differences. For targets near the capability frontier, selecting a model whose trajectories yield an informative coaching signal remains an open question. The generic-skill comparison is a minimal control; stronger controls, such as detailed expert-written efficiency guidance created without trace access, remain to be tested. Future work should test repeated runs, broader biomedical-agent settings, alternative model pairings and coaches, and supervised fine-tuning or reinforcement-learning policies trained using this trace representation. Overall, this study argues for evaluating biomedical agents jointly on answer quality, completion, and end-to-end resource use, and suggests that analysis-ready trajectories can support diagnosis and efficiency improvement without weight updates; the TraceCoach results are promising rather than definitive.

\paragraph{Large language model use disclosure.} LLMs were evaluated as systems and assisted with code and manuscript editing; all outputs were author-reviewed.

\begin{ack}
We thank Surag Nair for helpful guidance on benchmark design and agent workflow evaluation, Shulin Mao for biological insights and support with agent trace analysis, and Xiucheng Quek, Yang Yang, and Kang Wang for valuable suggestions on the project conception and study design. No funding beyond the authors' listed affiliations supported this work.
\end{ack}

\bibliographystyle{unsrtnat}
\bibliography{references}

\clearpage
\appendix
\counterwithin{table}{section}
\renewcommand{\thetable}{\thesection\arabic{table}}

\hypertarget{dataset-composition-and-evaluation-splits}{%
\section{Dataset composition and evaluation splits}\label{dataset-composition-and-evaluation-splits}}

\hypertarget{biomni-eval1-100}{%
\subsection{Biomni Eval1-100}\label{biomni-eval1-100}}

Biomni Eval1-100 is a fixed, balanced subset containing 10 questions from each of 10 source task families (Table A1). This population is used for cross-model benchmarking and as the cross-benchmark, out-of-distribution evaluation of TraceCoach.

\textbf{Table A1. Composition of the fixed Biomni Eval1-100 population.} Task-family labels follow benchmark identifiers; listed numeric suffixes form complete IDs as task\_family\_\_suffix.

\begin{longtable}[]{@{}
  >{\raggedright\arraybackslash}p{(\columnwidth - 4\tabcolsep) * \real{0.3438}}
  >{\raggedright\arraybackslash}p{(\columnwidth - 4\tabcolsep) * \real{0.0938}}
  >{\raggedright\arraybackslash}p{(\columnwidth - 4\tabcolsep) * \real{0.5625}}@{}}
\toprule\noalign{}
\begin{minipage}[b]{\linewidth}\raggedright
\textbf{Task family}
\end{minipage} & \begin{minipage}[b]{\linewidth}\raggedright
\textbf{n}
\end{minipage} & \begin{minipage}[b]{\linewidth}\raggedright
\textbf{Question IDs}
\end{minipage} \\
\midrule\noalign{}
\endhead
\bottomrule\noalign{}
\endlastfoot
crispr\_delivery & 10 & 20, 22, 10, 18, 42, 49, 7, 14, 28, 38 \\
gwas\_causal\_gene\_gwas\_catalog & 10 & 242, 630, 217, 35, 392, 591, 95, 170, 240, 460 \\
gwas\_causal\_gene\_opentargets & 10 & 35, 728, 170, 242, 654, 767, 801, 524, 645, 85 \\
gwas\_causal\_gene\_pharmaprojects & 10 & 1497, 687, 1435, 1554, 1588, 26, 749, 1045, 225, 229 \\
gwas\_variant\_prioritization & 10 & 116, 63, 134, 178, 202, 37, 48, 174, 50, 54 \\
lab\_bench\_dbqa & 10 & 269, 476, 190, 212, 350, 477, 53, 207, 303, 401 \\
lab\_bench\_seqqa & 10 & 171, 256, 292, 430, 448, 47, 533, 100, 563, 61 \\
patient\_gene\_detection & 10 & 269, 350, 259, 389, 43, 488, 53, 161, 303, 457 \\
rare\_disease\_diagnosis & 10 & 136, 63, 1, 32, 48, 57, 88, 132, 140, 52 \\
screen\_gene\_retrieval & 10 & 190, 207, 1, 105, 201, 269, 43, 212, 339, 80 \\
\textbf{Total} & \textbf{100} & \textbf{---} \\
\end{longtable}

\hypertarget{compbiobench-development-and-held-out-populations}{%
\subsection{CompBioBench development and held-out populations}\label{compbiobench-development-and-held-out-populations}}

The TraceCoach development population contains 15 CompBioBench questions, one from each of 15 derived task families (Table A2). The remaining 85 questions are the exact, mutually exclusive complement within CompBioBench-100 and form the held-out in-distribution evaluation population. The full 100-question set is used only for the cross-model baseline benchmark; the 15 development questions are not included in the primary held-out TraceCoach estimate.

\clearpage
\textbf{Table A2. CompBioBench coach-development population.}

\begin{longtable}[]{@{}
  >{\raggedright\arraybackslash}p{(\columnwidth - 2\tabcolsep) * \real{0.4795}}
  >{\raggedright\arraybackslash}p{(\columnwidth - 2\tabcolsep) * \real{0.5205}}@{}}
\toprule\noalign{}
\begin{minipage}[b]{\linewidth}\raggedright
\textbf{Derived task family}
\end{minipage} & \begin{minipage}[b]{\linewidth}\raggedright
\textbf{Question ID}
\end{minipage} \\
\midrule\noalign{}
\endhead
\bottomrule\noalign{}
\endlastfoot
annotate-variant-gene-impact & annotate-variant-gene-impact-q1 \\
exogenous-mix-reads & exogenous-mix-reads-q2 \\
encode-atac-pipeline & encode-atac-pipeline-q1 \\
sample-swap-atac & sample-swap-atac-q2 \\
enformer-basic & enformer-basic-q1 \\
calculate-average-gene-expression & calculate-average-gene-expression-q1 \\
perturb-seq-align & perturb-seq-align-q1 \\
compute-gccontent-promoter & compute-gccontent-promoter-q1 \\
genomic-state & genomic-state-q1 \\
retina-score-snps & retina-score-snps-q1 \\
align-one-sequence-to-reference & align-one-sequence-to-reference-q1 \\
contaminated-rna & contaminated-rna-q2 \\
read-proportions & read-proportions-q1 \\
three-way-barnyard & three-way-barnyard-q1 \\
conservation-lookup & conservation-lookup-q1 \\
\end{longtable}

\hypertarget{analysis-ready-trace-and-coaching-artifacts}{%
\section{Analysis-ready trace and coaching artifacts}\label{analysis-ready-trace-and-coaching-artifacts}}

\hypertarget{normalized-trace-structure-and-example}{%
\subsection{Normalized trace structure and example}\label{normalized-trace-structure-and-example}}

Table B1 summarizes the normalized trace structure used in this study. Required field groups are present in every released trace. Execution-level telemetry is optional because individual actions may not invoke a Biomni tool, database helper, HTTP endpoint, or subprocess. Optional fields are omitted when no corresponding activity is observed; numeric zero represents measured zero use rather than missing data. Each trace also records its schema version and how it was reconstructed; in traces of interrupted runs, unrecoverable text is marked \texttt{missing} and unmeasured values are null.

\textbf{Table B1. Field groups in the normalized trace representation.}

\begin{longtable}[]{@{}
  >{\raggedright\arraybackslash}p{(\columnwidth - 6\tabcolsep) * \real{0.2463}}
  >{\raggedright\arraybackslash}p{(\columnwidth - 6\tabcolsep) * \real{0.0746}}
  >{\raggedright\arraybackslash}p{(\columnwidth - 6\tabcolsep) * \real{0.1045}}
  >{\raggedright\arraybackslash}p{(\columnwidth - 6\tabcolsep) * \real{0.5746}}@{}}
\toprule\noalign{}
\begin{minipage}[b]{\linewidth}\raggedright
\textbf{Field}
\end{minipage} & \begin{minipage}[b]{\linewidth}\raggedright
\textbf{Type}
\end{minipage} & \begin{minipage}[b]{\linewidth}\raggedright
\textbf{Required}
\end{minipage} & \begin{minipage}[b]{\linewidth}\raggedright
\textbf{Description}
\end{minipage} \\
\midrule\noalign{}
\endhead
\bottomrule\noalign{}
\endlastfoot
question\_id & string & Yes & Unique identifier for the task instance \\
outcome & object & Yes & Run status, prediction, reference answer, and correctness \\
aggregates & object & Yes & Question-level token, round, and timing totals \\
\makecell[l]{pre\_conversation\_\\tool\_selection} & object & Yes & Tokens and latency of Biomni's initial tool-selection call \\
conversation & array & Yes & Ordered prompt, reasoning/action, observation, and solution records \\
conversation{[}{]}.execution & object & No & Execution wall time and observed tool, helper, HTTP, or subprocess activity \\
\end{longtable}

The example below is a shortened version of a finalized GPT-5.6-terra-default Eval1 trace. Long message strings are replaced by ellipses for presentation, whereas the outcome and resource measurements are unchanged. The human/execution\_observation record is framework output, not an additional human turn.

\begin{lstlisting}[caption={Shortened normalized trace example.}]
{
  "question_id": "rare_disease_diagnosis__52",
  "outcome": {
    "run_status": "ok",
    "predicted_answer": {
      "disease_name": "Miller syndrome (postaxial acrofacial dysostosis)",
      "OMIM_ID": "263750"
    },
    "reference_answer": {
      "disease_name": "Postaxial acrofacial dysostosis",
      "OMIM_ID": "263750"
    },
    "correct": true
  },
  "aggregates": {
    "reasoning_rounds": 2,
    "main_model_calls_including_tool_selection": 3,
    "main_model_total_tokens_including_tool_selection": 21233,
    "db_helper_calls": 2,
    "db_helper_total_tokens": 16480,
    "main_model_llm_time_s_including_tool_selection": 11.78,
    "execution_time_s": 11.24
  },
  "pre_conversation_tool_selection": {
    "input_tokens": 11348,
    "output_tokens": 215,
    "llm_time_s": 3.905
  },
  "conversation": [
    {
      "type": "human",
      "kind": "initial_prompt",
      "content": "Diagnose the rare disease from seven HPO phenotypes and candidate gene ENSG00000102967; return disease_name and OMIM_ID."
    },
    {
      "type": "ai",
      "reasoning_step": 0,
      "content": "Resolve the Ensembl gene and compare its disease/phenotype associations. <execute>query_ensembl(...); query_monarch(...)</execute>",
      "input_tokens": 2462,
      "output_tokens": 276,
      "llm_time_s": 3.815
    },
    {
      "type": "human",
      "kind": "execution_observation",
      "for_reasoning_step": 0,
      "content": "<observation>ENSG00000102967 maps to DHODH; records associate it with Miller syndrome and overlapping HPO terms ...</observation>",
      "execution": {
        "wall_time_s": 11.235,
        "biomni_tools_in_code": [
          "query_ensembl",
          "query_monarch"
        ],
        "db_helper_llm": {
          "calls": 2,
          "tokens": {
            "input": 16011,
            "output": 469,
            "total": 16480
          }
        },
        "observed_io": [
          {
            "kind": "http",
            "label": "rest.ensembl.org",
            "duration_s": 2.496,
            "ok": true
          },
          {
            "kind": "http",
            "label": "api.monarchinitiative.org",
            "duration_s": 0.463,
            "ok": true
          }
        ]
      }
    },
    {
      "type": "ai",
      "reasoning_step": 1,
      "content": "<solution>{'disease_name': 'Miller syndrome', 'OMIM_ID': '263750'}</solution>",
      "input_tokens": 6658,
      "output_tokens": 274,
      "llm_time_s": 4.056
    }
  ]
}
\end{lstlisting}

\clearpage
\hypertarget{paired-analysis-example}{%
\subsection{Paired-analysis example}\label{paired-analysis-example}}

Stage 1 produces one structured diagnosis per paired development question. The following record is faithfully condensed from the analysis of a ClinVar variant-classification task.

\begin{lstlisting}[caption={Condensed paired-analysis example.}]
{
  "question_id": "annotate-variant-gene-impact-q1",
  "analysis": {
    "comparison_summary": "Both traces used one direct ClinVar lookup, found the exact HGVS record, and answered 'pathogenic' correctly after two reasoning rounds ...",
    "efficiency_analysis": "The mandatory selector dominated main-model consumption. Both traces printed a complete ClinVar record although only identity and classification were needed ...",
    "answer_quality_analysis": "Both answers were supported by an exact HGVS match and the explicit Pathogenic label ...",
    "step_optimization_analysis": "Retain the direct lookup, emit only decision-relevant fields, and answer immediately after the exact classification is observed ...",
    "overall_improvement_analysis": "Use one exact query, compact the evidence to identity plus classification, and emit the requested answer ...",
    "uncertainties": [
      "Token counts are not perfectly commensurate across model tokenizers.",
      "Absolute model-call latency is not comparable across deployments."
    ]
  }
}
\end{lstlisting}

\hypertarget{coach-prompts-and-structured-outputs}{%
\subsection{Coach prompts and structured outputs}\label{coach-prompts-and-structured-outputs}}

The coach operates in two sequential stages (Table B2). Both prompts state the observable Biomni runtime semantics: a mandatory pre-conversation selector, a full-history reasoning loop, separate main-model and helper costs, whole-action execution time, and fixed externally supplied correctness labels. They also state the optimization objective as reducing per-question resource use while maintaining comparable aggregate answer quality.

\textbf{Table B2. Concise TraceCoach prompt and schema contract.}

\begin{longtable}[]{@{}
  >{\raggedright\arraybackslash}p{(\columnwidth - 6\tabcolsep) * \real{0.0618}}
  >{\raggedright\arraybackslash}p{(\columnwidth - 6\tabcolsep) * \real{0.2352}}
  >{\raggedright\arraybackslash}p{(\columnwidth - 6\tabcolsep) * \real{0.3729}}
  >{\raggedright\arraybackslash}p{(\columnwidth - 6\tabcolsep) * \real{0.3302}}@{}}
\toprule\noalign{}
\begin{minipage}[b]{\linewidth}\raggedright
\textbf{Stage}
\end{minipage} & \begin{minipage}[b]{\linewidth}\raggedright
\textbf{Input}
\end{minipage} & \begin{minipage}[b]{\linewidth}\raggedright
\textbf{Prompted operation}
\end{minipage} & \begin{minipage}[b]{\linewidth}\raggedright
\textbf{Structured output}
\end{minipage} \\
\midrule\noalign{}
\endhead
\bottomrule\noalign{}
\endlastfoot
1. Paired diagnosis & Same-question Qwen target and GPT-high reference traces, including outcome and step-aligned costs & Compare answer support, trajectory choices, execution actions, and efficiency; identify evidence-backed improvements without writing a reusable policy & comparison\_summary, efficiency\_analysis, answer\_quality\_analysis, step\_optimization\_analysis, overall\_improvement\_analysis, uncertainties \\
2. Cross-case synthesis & The 15 Stage-1 analyses; raw traces are not re-sent & Retain recurring, observable, operational principles; reject benchmark answers, identifiers, paths, exact queries, one-off APIs, and brittle task templates & skill\_markdown, synthesis\_summary, risks \\
\end{longtable}

Stage 1 is explicitly instructed not to treat the reference model as an oracle or to re-grade supplied answers. Stage 2 receives analyses rather than raw trajectories, which separates detailed case diagnosis from cross-case abstraction. The finalized runtime artifact is reproduced in Appendix D.

\hypertarget{coach-development-results}{%
\section{Coach-development results}\label{coach-development-results}}

Table C1 reports the paired Qwen results on the 15 questions used to construct the TraceCoach skill. Because these are the same questions used for skill synthesis, the results characterize the development signal rather than provide an independent estimate of generalization.

Relative to the disjoint held-out in-distribution population, the development set showed larger favorable point-estimate changes in accuracy (+20.0 percentage points), main-model tokens (−42.8\%), database-helper tokens (−81.4\%), rounds (−32.3\%), and model-call time (−26.1\%). This stronger apparent response is consistent with optimization to the seen development traces and should not be interpreted as the expected held-out effect. The pattern was not uniformly favorable even on the development set: completion remained 13/15, execution time increased by 35.9\%, and total time was essentially unchanged (+2.1\%). Together with the broad intervals from only 15 heterogeneous questions, these mixed results make Table C1 a record of development behavior; the held-out 85-question comparison remains the primary in-distribution evaluation.

\begin{table}[H]
\centering
\caption{Paired Qwen baseline and TraceCoach results on the coach-development set (point estimate [95\% CI]). Accuracy CIs are Wilson; resource-mean CIs use question-level bootstrap, and $\Delta$ CIs use paired question-level bootstrap ($B=20{,}000$).}
\label{tab:coach-development}
\vspace{-0.35em}
\begingroup
\scriptsize
\setlength{\tabcolsep}{2.35pt}
\renewcommand{\arraystretch}{1.00}
\resizebox{\textwidth}{!}{%
\begin{tabular}{@{}lcccccccc@{}}
\toprule
Condition & \makecell{Completion\\(C/E/T)} & \makecell{Accuracy\\(\%)} &
\makecell{Main\\tok/q} & \makecell{DB helper\\tok/q} & \makecell{Rounds/q} &
\makecell{Model-call\\min/q} & \makecell{Execute\\min/q} & \makecell{Total\\min/q} \\
\midrule
\multicolumn{9}{l}{\textit{(a) CompBioBench coach-development, n=15}} \\
Baseline & 13/1/1 & \makecell{26.7\\{\scriptsize [10.9, 52.0]}} & \makecell{1.54M\\{\scriptsize [350.38K, 3.16M]}} & \makecell{40.50K\\{\scriptsize [349, 117.09K]}} & \makecell{47.00\\{\scriptsize [23.07, 81.73]}} & \makecell{19.90\\{\scriptsize [8.61, 33.92]}} & \textbf{\makecell{16.56\\{\scriptsize [5.27, 33.00]}}} & \textbf{\makecell{36.47\\{\scriptsize [18.25, 57.47]}}} \\
TraceCoach & 13/0/2 & \textbf{\makecell{46.7\\{\scriptsize [24.8, 69.9]}}} & \textbf{\makecell{883.42K\\{\scriptsize [251.22K, 1.77M]}}} & \textbf{\makecell{7.54K\\{\scriptsize [1.56K, 15.14K]}}} & \textbf{\makecell{31.80\\{\scriptsize [17.80, 47.87]}}} & \textbf{\makecell{14.72\\{\scriptsize [5.74, 26.23]}}} & \makecell{22.51\\{\scriptsize [5.51, 43.72]}} & \makecell{37.22\\{\scriptsize [17.31, 59.69]}} \\
$\Delta$ &  & \makecell{+20.0 pp\\{\scriptsize [$-$6.7, +46.7]}} & \makecell{$-$42.8\%\\{\scriptsize [$-$80.0, +55.7]}} & \makecell{$-$81.4\%\\{\scriptsize [$-$91.2, +223.3]}} & \makecell{$-$32.3\%\\{\scriptsize [$-$60.0, +17.3]}} & \makecell{$-$26.1\%\\{\scriptsize [$-$63.9, +33.1]}} & \makecell{+35.9\%\\{\scriptsize [$-$46.8, +239.8]}} & \makecell{+2.1\%\\{\scriptsize [$-$46.5, +85.5]}} \\
\bottomrule
\end{tabular}}
\endgroup
\vspace{-0.45em}
\begin{minipage}{\textwidth}\scriptsize Completion is complete/error/timeout (C/E/T). Negative resource effects favor TraceCoach.\end{minipage}
\end{table}

\FloatBarrier

\hypertarget{finalized-tracecoach-skill}{%
\section{Finalized TraceCoach skill}\label{finalized-tracecoach-skill}}

The following text is the complete synthesized skill used in the reported TraceCoach conditions.

\paragraph{Efficient computational-biology loop.}
\begin{itemize}[leftmargin=*,nosep]
\item \textbf{Frame first.} Fix the analysis unit and denominator, coordinate convention, assembly/release, strand and interval semantics, and output contract before computing. Aggregate at that unit; never substitute proxy taxa, samples, or annotations.
\item \textbf{Inspect once.} Inspect schema, dimensions, counts, identifiers, and a few records in one bounded Python action. Use format-aware parsers, preserve record boundaries, and compare feature names and order before cross-dataset operations. Print only decision-relevant summaries.
\item \textbf{Validate before scale.} Combine loading, premise checks, and calculation when practical. Before bulk work, assert interval length, reference allele/base, labels, required normalization, primary-record handling, and coordinate/strand transforms. Search exact motifs per record on both strands before approximate alignment. Mapping must include both orientations and retain multimapping ties.
\item \textbf{Use the light path.} Prefer authoritative, release-matched structured or local data and direct access over broad search or LLM-backed helpers. Check tools once; after an executor failure, switch to known Python. Pilot large downloads, builds, workflows, or serial queries. Batch requests, persist partial results, cache results, vectorize scans, extract only needed archive members, use safe concurrency, and preserve time to finalize.
\item \textbf{Keep context small.} Do not print full sequences, tables, mappings, trees, logs, package lists, or raw errors. Save artifacts in the workspace and return compact counts, relevant fields, top candidates, assertions, and status. Reuse retained data.
\item \textbf{Control the loop.} Never repeat an identical failed or empty action. After two no-progress observations, pivot once or stop with the best-supported result or explicit indeterminacy. Unstable thresholds, infeasible estimates, overlapping controls, or contradictory diagnostics indicate model failure; do not clip or rationalize them. After obtaining a candidate, use one focused validation only if it can change the answer; broad sweeps cannot repair non-identifiability.
\item \textbf{Finish.} Once direct evidence and invariants support the result, stop and emit exactly the requested bare format, without recap or a print-only action.
\end{itemize}

\hypertarget{experimental-implementation-and-run-guardrails}{%
\section{Experimental implementation and run guardrails}\label{experimental-implementation-and-run-guardrails}}

The Biomni agent framework, question runner, per-question workspaces, and all tool and code execution ran on a dedicated agent-execution node with a 32-core Intel Xeon 6975P-C CPU, 128 GB RAM, and one NVIDIA RTX PRO 4500 Blackwell GPU. All main- and helper-model inference was isolated from this runtime and accessed through network endpoints. Qwen-3.6-27B was served with vLLM on a separate, isolated model-serving node equipped with one 96 GB NVIDIA RTX PRO 6000 Blackwell GPU, with thinking mode disabled. GPT-5.6-terra was accessed through Azure OpenAI, and Sonnet-5 through AWS Bedrock. All conditions used Sonnet-5 through AWS Bedrock as the secondary database helper, whose tokens were counted separately from the main model. Model weights were fixed throughout the study, and the default and high GPT conditions denote provider reasoning-effort settings rather than matched compute across model families.

The guardrails and status mapping applied uniformly across conditions are specified in Section 3.4.

\hypertarget{scoring-routes-and-manual-review}{%
\section{Scoring routes and manual review}\label{scoring-routes-and-manual-review}}

Table F1 summarizes the final scoring routes. Native benchmark scoring or strict solution matching resolved deterministic positives; remaining completed outputs were evaluated by the prompt-aware judge and manually reviewed. Errors and timeouts were assigned incorrect.

\textbf{Table F1. Final scoring routes for the populations reported in the main cross-model and paired evaluations.}

\begin{longtable}[]{@{}
  >{\raggedright\arraybackslash}p{(\columnwidth - 10\tabcolsep) * \real{0.1615}}
  >{\raggedright\arraybackslash}p{(\columnwidth - 10\tabcolsep) * \real{0.1429}}
  >{\raggedright\arraybackslash}p{(\columnwidth - 10\tabcolsep) * \real{0.1677}}
  >{\raggedright\arraybackslash}p{(\columnwidth - 10\tabcolsep) * \real{0.2360}}
  >{\raggedright\arraybackslash}p{(\columnwidth - 10\tabcolsep) * \real{0.1739}}
  >{\raggedright\arraybackslash}p{(\columnwidth - 10\tabcolsep) * \real{0.1180}}@{}}
\toprule\noalign{}
\begin{minipage}[b]{\linewidth}\raggedright
\textbf{Dataset / population}
\end{minipage} & \begin{minipage}[b]{\linewidth}\raggedright
\textbf{Condition}
\end{minipage} & \begin{minipage}[b]{\linewidth}\raggedright
\textbf{Deterministic correct}
\end{minipage} & \begin{minipage}[b]{\linewidth}\raggedright
\textbf{Reviewed LLM correct / incorrect}
\end{minipage} & \begin{minipage}[b]{\linewidth}\raggedright
\textbf{Non-complete incorrect}
\end{minipage} & \begin{minipage}[b]{\linewidth}\raggedright
\textbf{Final correct}
\end{minipage} \\
\midrule\noalign{}
\endhead
\bottomrule\noalign{}
\endlastfoot
Biomni Eval1-100 & Qwen baseline & 59 & 3 / 38 & 0 & 62 / 100 \\
Biomni Eval1-100 & Sonnet-5 default & 50 & 18 / 32 & 0 & 68 / 100 \\
Biomni Eval1-100 & GPT-5.6-terra default & 31 & 31 / 38 & 0 & 62 / 100 \\
Biomni Eval1-100 & GPT-5.6-terra high & 34 & 32 / 34 & 0 & 66 / 100 \\
Biomni Eval1-100 & Qwen + TraceCoach & 63 & 0 / 37 & 0 & 63 / 100 \\
CompBioBench-100 & Qwen baseline & 39 & 0 / 46 & 15 & 39 / 100 \\
CompBioBench-100 & Sonnet-5 default & 72 & 2 / 23 & 3 & 74 / 100 \\
CompBioBench-100 & GPT-5.6-terra default & 52 & 16 / 31 & 1 & 68 / 100 \\
CompBioBench-100 & GPT-5.6-terra high & 65 & 13 / 21 & 1 & 78 / 100 \\
CompBioBench held-out 85 & Qwen baseline & 35 & 0 / 37 & 13 & 35 / 85 \\
CompBioBench held-out 85 & Qwen + TraceCoach & 40 & 0 / 35 & 10 & 40 / 85 \\
\end{longtable}

\hypertarget{long-execution-attribution-details}{%
\section{Long-execution attribution details}\label{long-execution-attribution-details}}

Long execution events were assigned to remote-API or subprocess dominance when the corresponding recorded duration accounted for at least 50\% of execution wall time. Otherwise, events with observed Biomni tool or helper activity were tool/helper-associated, and the remainder were local/unattributed. Nested telemetry was used only for attribution and was not added to execution wall time.

The recorded activities clarify what these categories represent. Remote API telemetry consisted of HTTP requests to biomedical resources, principally the EBI GWAS Catalog and, in one CompBioBench event, JASPAR. Both subprocess-dominated events were 30-min Caper-managed WDL/Cromwell workflows for the same ATAC-seq pipeline task. Other observed subprocesses included bigWigSummary, Bowtie2, Kallisto, MACS2, BWA, wget, curl, and compression utilities, but their recorded durations did not dominate the corresponding long intervals. Tool/helper-associated events were concentrated in sequence analysis: 29/32 included blast\_sequence, with the remaining events involving run\_python\_repl or query\_ensembl. Local/unattributed does not establish pure local computation; it denotes an interval with neither a dominant captured API/subprocess duration nor observed Biomni tool/helper activity. Visible code in this class commonly performed iterative Python computation or local file processing, although some activity may have been subdominant or uninstrumented.
\clearpage
\hypertarget{generic-efficiency-skill-ablation}{%
\section{Generic efficiency skill ablation}\label{generic-efficiency-skill-ablation}}

We compared TraceCoach with a direct, trace-independent efficiency instruction applied through the same opt-in skill mechanism. Both conditions used the same frozen Qwen-3.6-27B model, tool selector, database helper, and runtime configuration; only the injected skill differed. The generic skill was:

\begin{quote}
\small
\textbf{Generic Efficiency Skill.} For each question, prioritize end-to-end efficiency. Reduce main-model token consumption and shorten reasoning and execution time so that the task requires less work and finishes faster. Treat database-helper token consumption as a secondary efficiency cost. Maintain answer quality at a level comparable to the baseline; do not replace the efficiency objective with additional work aimed only at maximizing accuracy. Prefer accuracy improvements when they accompany efficiency improvements. Consider all efficiency components jointly, without fixed weights or a prescribed optimization mechanism.
\end{quote}

\begin{table}[H]
\centering
\caption{Generic efficiency skill ablation for Qwen-3.6-27B. Values are point estimates [95\% CIs]. Accuracy CIs are Wilson; resource-mean CIs use question-level bootstrap, and $\Delta$ CIs use paired question-level bootstrap ($B=20{,}000$; seed=20260811). $\Delta$ is TraceCoach minus the generic efficiency skill.}
\label{tab:generic-efficiency-ablation}
\vspace{-0.20em}
\begingroup
\scriptsize
\setlength{\tabcolsep}{2.35pt}
\renewcommand{\arraystretch}{1.00}
\resizebox{\textwidth}{!}{%
\begin{tabular}{@{}lcccccccc@{}}
\toprule
Condition & \makecell{Completion\\(C/E/T)} & \makecell{Accuracy\\(\%)} &
\makecell{Main\\tok/q} & \makecell{DB helper\\tok/q} & \makecell{Rounds/q} &
\makecell{Model-call\\min/q} & \makecell{Execute\\min/q} & \makecell{Total\\min/q} \\
\midrule
\multicolumn{9}{l}{\textit{(a) Biomni Eval1-100, n=100}} \\
Baseline & 100/0/0 & \makecell{62.0\\{\scriptsize [52.2, 70.9]}} & \makecell{636.23K\\{\scriptsize [446.62K, 853.96K]}} & \makecell{86.55K\\{\scriptsize [53.67K, 126.12K]}} & \makecell{27.03\\{\scriptsize [21.61, 33.24]}} & \makecell{8.36\\{\scriptsize [6.95, 9.90]}} & \makecell{2.60\\{\scriptsize [1.68, 3.84]}} & \makecell{10.96\\{\scriptsize [9.02, 13.07]}} \\
Generic skill & 100/0/0 & \makecell{61.0\\{\scriptsize [51.2, 70.0]}} & \makecell{570.25K\\{\scriptsize [398.32K, 782.88K]}} & \makecell{113.13K\\{\scriptsize [76.22K, 154.18K]}} & \makecell{24.50\\{\scriptsize [19.96, 29.73]}} & \makecell{7.94\\{\scriptsize [6.54, 9.53]}} & \makecell{5.19\\{\scriptsize [3.05, 7.71]}} & \makecell{13.12\\{\scriptsize [10.10, 16.57]}} \\
TraceCoach & 100/0/0 & \makecell{63.0\\{\scriptsize [53.2, 71.8]}} & \makecell{433.79K\\{\scriptsize [334.23K, 543.82K]}} & \makecell{70.21K\\{\scriptsize [44.19K, 101.41K]}} & \makecell{21.27\\{\scriptsize [18.10, 24.66]}} & \makecell{7.12\\{\scriptsize [6.01, 8.30]}} & \makecell{2.38\\{\scriptsize [1.58, 3.36]}} & \makecell{9.50\\{\scriptsize [7.79, 11.35]}} \\
\makecell[l]{$\Delta$\\(TraceCoach $-$ Generic)} &  & \makecell{+2.0 pp\\{\scriptsize [$-$7.0, +11.0]}} & \makecell{$-$23.9\%\\{\scriptsize [$-$41.1, +1.2]}} & \makecell{$-$37.9\%\\{\scriptsize [$-$60.8, $-$5.7]}} & \makecell{$-$13.2\%\\{\scriptsize [$-$26.0, +1.9]}} & \makecell{$-$10.3\%\\{\scriptsize [$-$23.9, +6.0]}} & \makecell{$-$54.1\%\\{\scriptsize [$-$68.2, $-$32.0]}} & \makecell{$-$27.6\%\\{\scriptsize [$-$41.3, $-$10.0]}} \\
\addlinespace[2pt]\midrule\addlinespace[2pt]
\multicolumn{9}{l}{\textit{(b) CompBioBench held-out in-distribution, n=85}} \\
Baseline & 72/1/12 & \makecell{41.2\\{\scriptsize [31.3, 51.8]}} & \makecell{1.14M\\{\scriptsize [825.84K, 1.55M]}} & \makecell{96.52K\\{\scriptsize [6.57K, 269.31K]}} & \makecell{45.29\\{\scriptsize [37.93, 53.48]}} & \makecell{17.15\\{\scriptsize [14.01, 20.60]}} & \makecell{22.21\\{\scriptsize [15.44, 29.68]}} & \makecell{39.36\\{\scriptsize [31.28, 48.04]}} \\
Generic skill & 70/8/7 & \makecell{32.9\\{\scriptsize [23.9, 43.5]}} & \makecell{1.11M\\{\scriptsize [804.65K, 1.45M]}} & \makecell{78.03K\\{\scriptsize [6.88K, 212.03K]}} & \makecell{42.09\\{\scriptsize [35.14, 49.32]}} & \makecell{15.39\\{\scriptsize [12.27, 18.74]}} & \makecell{18.03\\{\scriptsize [11.73, 25.12]}} & \makecell{33.42\\{\scriptsize [26.02, 41.38]}} \\
TraceCoach & 75/2/8 & \makecell{47.1\\{\scriptsize [36.8, 57.6]}} & \makecell{1.12M\\{\scriptsize [848.25K, 1.41M]}} & \makecell{75.24K\\{\scriptsize [2.92K, 217.42K]}} & \makecell{42.92\\{\scriptsize [35.98, 50.29]}} & \makecell{15.85\\{\scriptsize [12.91, 18.95]}} & \makecell{17.31\\{\scriptsize [11.51, 23.87]}} & \makecell{33.16\\{\scriptsize [26.00, 40.86]}} \\
\makecell[l]{$\Delta$\\(TraceCoach $-$ Generic)} &  & \makecell{+14.1 pp\\{\scriptsize [+4.7, +23.5]}} & \makecell{+0.6\%\\{\scriptsize [$-$21.7, +31.2]}} & \makecell{$-$3.6\%\\{\scriptsize [$-$79.6, +7.2]}} & \makecell{+2.0\%\\{\scriptsize [$-$10.2, +16.1]}} & \makecell{+3.0\%\\{\scriptsize [$-$15.4, +24.9]}} & \makecell{$-$4.0\%\\{\scriptsize [$-$27.0, +25.8]}} & \makecell{$-$0.8\%\\{\scriptsize [$-$16.5, +16.6]}} \\
\bottomrule
\end{tabular}}
\endgroup
\vspace{-0.20em}
\begin{minipage}{\textwidth}\scriptsize Completion is complete/error/timeout (C/E/T). Negative resource effects favor TraceCoach.\end{minipage}
\end{table}

On Eval1-100, TraceCoach had lower resource-use point estimates than the generic skill while observed accuracy was similar. On the more complex held-out CompBioBench tasks, the generic skill and TraceCoach produced broadly similar resource-use point estimates, but TraceCoach achieved substantially higher observed accuracy (47.1\% vs.\ 32.9\%). The generic instruction may have encouraged overly aggressive simplification of reasoning and computation for these workflows. In addition, its eight run errors comprised four RAM-guard terminations and four main-model context-window overflows, both of which truncated resource consumption before normal completion. Early termination may therefore have lowered the generic condition's observed mean resource use and reduced the apparent resource gap from TraceCoach. Comparable average resource use on CompBioBench therefore did not indicate a comparable efficiency--accuracy trade-off.

\clearpage
\hypertarget{exploratory-transfer-to-sonnet-5}{%
\section{Exploratory transfer to Sonnet-5}\label{exploratory-transfer-to-sonnet-5}}

TraceCoach was developed for Qwen: the skill was synthesized from paired GPT-5.6-terra-high reference traces and Qwen target traces. As an additional exploratory check, we applied this unchanged, Qwen-derived skill to Sonnet-5. This experiment was not part of the primary target-model evaluation and was not used to revise the skill. The Sonnet-5 baseline and TraceCoach conditions used the same model service, tool selector, database helper, and execution environment.

\begin{table}[H]
\centering
\caption{Paired Sonnet-5 baseline and TraceCoach results (point estimate [95\% CI]). Accuracy CIs are Wilson; resource-mean CIs use question-level bootstrap, and $\Delta$ CIs use paired question-level bootstrap ($B=20{,}000$).}
\label{tab:sonnet-transfer}
\vspace{-0.20em}
\begingroup
\scriptsize
\setlength{\tabcolsep}{2.35pt}
\renewcommand{\arraystretch}{1.00}
\resizebox{\textwidth}{!}{%
\begin{tabular}{@{}lcccccccc@{}}
\toprule
Condition & \makecell{Completion\\(C/E/T)} & \makecell{Accuracy\\(\%)} &
\makecell{Main\\tok/q} & \makecell{DB helper\\tok/q} & \makecell{Rounds/q} &
\makecell{Model-call\\min/q} & \makecell{Execute\\min/q} & \makecell{Total\\min/q} \\
\midrule
\multicolumn{9}{l}{\textit{(a) Biomni Eval1-100, n=100}} \\
Baseline & 100/0/0 & \makecell{68.0\\{\scriptsize [58.3, 76.3]}} & \makecell{582.94K\\{\scriptsize [204.27K, 1.24M]}} & \makecell{91.46K\\{\scriptsize [54.56K, 137.04K]}} & \makecell{15.16\\{\scriptsize [10.51, 21.63]}} & \makecell{1.59\\{\scriptsize [1.08, 2.33]}} & \textbf{\makecell{1.70\\{\scriptsize [0.84, 2.98]}}} & \makecell{3.29\\{\scriptsize [2.02, 5.00]}} \\
TraceCoach & 100/0/0 & \textbf{\makecell{73.0\\{\scriptsize [63.6, 80.7]}}} & \textbf{\makecell{328.02K\\{\scriptsize [133.19K, 653.81K]}}} & \textbf{\makecell{38.64K\\{\scriptsize [21.16K, 60.98K]}}} & \textbf{\makecell{12.15\\{\scriptsize [8.32, 17.10]}}} & \textbf{\makecell{1.28\\{\scriptsize [0.85, 1.87]}}} & \makecell{1.89\\{\scriptsize [0.72, 3.46]}} & \textbf{\makecell{3.17\\{\scriptsize [1.66, 5.26]}}} \\
$\Delta$ &  & \makecell{+5.0 pp\\{\scriptsize [$-$1.0, +12.0]}} & \makecell{$-$43.7\%\\{\scriptsize [$-$59.5, $-$8.8]}} & \makecell{$-$57.8\%\\{\scriptsize [$-$70.3, $-$45.0]}} & \makecell{$-$19.9\%\\{\scriptsize [$-$35.0, $-$1.0]}} & \makecell{$-$19.2\%\\{\scriptsize [$-$35.3, $-$0.1]}} & \makecell{+11.0\%\\{\scriptsize [$-$59.7, +144.2]}} & \makecell{$-$3.6\%\\{\scriptsize [$-$47.8, +52.9]}} \\
\addlinespace[2pt]\midrule\addlinespace[2pt]
\multicolumn{9}{l}{\textit{(b) CompBioBench held-out in-distribution, n=85}} \\
Baseline & 83/1/1 & \makecell{74.1\\{\scriptsize [63.9, 82.2]}} & \makecell{1.61M\\{\scriptsize [1.03M, 2.33M]}} & \textbf{\makecell{5.39K\\{\scriptsize [2.37K, 9.24K]}}} & \makecell{44.13\\{\scriptsize [35.80, 53.53]}} & \makecell{6.20\\{\scriptsize [4.02, 9.10]}} & \makecell{10.17\\{\scriptsize [6.20, 14.71]}} & \makecell{16.37\\{\scriptsize [11.38, 21.98]}} \\
TraceCoach & 84/0/1 & \textbf{\makecell{76.5\\{\scriptsize [66.4, 84.2]}}} & \textbf{\makecell{1.35M\\{\scriptsize [937.09K, 1.84M]}}} & \makecell{6.19K\\{\scriptsize [2.58K, 10.70K]}} & \textbf{\makecell{41.26\\{\scriptsize [33.85, 49.22]}}} & \textbf{\makecell{6.13\\{\scriptsize [4.54, 7.94]}}} & \textbf{\makecell{7.64\\{\scriptsize [4.75, 11.27]}}} & \textbf{\makecell{13.77\\{\scriptsize [10.00, 18.14]}}} \\
$\Delta$ & +1 completed & \makecell{+2.4 pp\\{\scriptsize [$-$7.1, +11.8]}} & \makecell{$-$16.3\%\\{\scriptsize [$-$37.3, +18.4]}} & \makecell{+14.7\%\\{\scriptsize [$-$41.4, +119.6]}} & \makecell{$-$6.5\%\\{\scriptsize [$-$18.5, +8.8]}} & \makecell{$-$1.1\%\\{\scriptsize [$-$26.7, +35.1]}} & \makecell{$-$24.9\%\\{\scriptsize [$-$55.0, +26.1]}} & \makecell{$-$15.9\%\\{\scriptsize [$-$39.4, +17.2]}} \\
\bottomrule
\end{tabular}}
\endgroup
\vspace{-0.20em}
\begin{minipage}{\textwidth}\scriptsize Completion is complete/error/timeout (C/E/T). Negative resource effects favor TraceCoach.\end{minipage}
\end{table}

Table~\ref{tab:sonnet-transfer} reports this secondary analysis. On Eval1-100, the TraceCoach condition increased the accuracy point estimate from 68.0\% to 73.0\% while reducing main-model tokens by 43.7\%, database-helper tokens by 57.8\%, rounds by 19.9\%, and model-call time by 19.2\%. Execution time increased by 11.0\%, and total time changed by −3.6\% with a wide interval. On held-out CompBioBench-85, completion increased from 83 to 84 and accuracy from 74.1\% to 76.5\%; main-model tokens, execution time, and total time decreased by 16.3\%, 24.9\%, and 15.9\% in point estimate, respectively, while database-helper tokens increased by 14.7\%. Thus, applying the Qwen-derived guidance to Sonnet-5 produced favorable point estimates in several resource dimensions, with effects varying across metrics and benchmarks.

\hypertarget{software-and-benchmark-licenses}{%
\section{Software and benchmark licenses}\label{app:licenses}}

The Biomni agent framework is distributed under the Apache License 2.0
(\url{https://github.com/snap-stanford/Biomni/blob/main/LICENSE}). Biomni's data-lake licensing and commercial-mode configuration are documented at
(\url{https://github.com/snap-stanford/Biomni/blob/main/license_info.md}). The
CompBioBench runner is distributed under the MIT License
(\url{https://github.com/Genentech/compbiobench-runner/blob/main/LICENSE}), and
the benchmark dataset is released under CC BY 4.0
(\url{https://huggingface.co/datasets/Genentech/compbiobench-data-v1}).
No upstream data-lake copy is redistributed by this work.

\clearpage
\input{checklist_aidar2026_camera_ready.tex}

\end{document}

%% file: checklist_aidar2026_camera_ready.tex
\section*{NeurIPS Paper Checklist}

\begin{enumerate}

\item {\bf Claims}
    \item[] Question: Do the main claims made in the abstract and introduction accurately reflect the paper's contributions and scope?
    \item[] Answer: \answerYes{}
    \item[] Justification: The abstract and Section~1 distinguish the normalized trace representation, cross-model benchmark and trace analysis, and TraceCoach evaluation. Sections~4 and~5 provide the corresponding evidence and qualify the scope and uncertainty of the findings.
    \item[] Guidelines:
    \begin{itemize}
        \item The answer \answerNA{} means that the abstract and introduction do not include the claims made in the paper.
        \item The abstract and/or introduction should clearly state the claims made, including the contributions made in the paper and important assumptions and limitations. A \answerNo{} or \answerNA{} answer to this question will not be perceived well by the reviewers.
        \item The claims made should match theoretical and experimental results, and reflect how much the results can be expected to generalize to other settings.
        \item It is fine to include aspirational goals as motivation as long as it is clear that these goals are not attained by the paper.
    \end{itemize}

\item {\bf Limitations}
    \item[] Question: Does the paper discuss the limitations of the work performed by the authors?
    \item[] Answer: \answerYes{}
    \item[] Justification: Section~5.4 discusses the single-run design, the use of one agent framework and two benchmark populations, Eval1 subset sampling, deployment-dependent cross-model measurements, incomplete local-execution attribution, and TraceCoach's limited development scope and dependence on model pairs that provide informative trajectory contrasts.
    \item[] Guidelines:
    \begin{itemize}
        \item The answer \answerNA{} means that the paper has no limitation while the answer \answerNo{} means that the paper has limitations, but those are not discussed in the paper.
        \item The authors are encouraged to create a separate ``Limitations'' section in their paper.
        \item The paper should point out any strong assumptions and how robust the results are to violations of these assumptions (e.g., independence assumptions, noiseless settings, model well-specification, asymptotic approximations only holding locally). The authors should reflect on how these assumptions might be violated in practice and what the implications would be.
        \item The authors should reflect on the scope of the claims made, e.g., if the approach was only tested on a few datasets or with a few runs. In general, empirical results often depend on implicit assumptions, which should be articulated.
        \item The authors should reflect on the factors that influence the performance of the approach. For example, a facial recognition algorithm may perform poorly when image resolution is low or images are taken in low lighting. Or a speech-to-text system might not be used reliably to provide closed captions for online lectures because it fails to handle technical jargon.
        \item The authors should discuss the computational efficiency of the proposed algorithms and how they scale with dataset size.
        \item If applicable, the authors should discuss possible limitations of their approach to address problems of privacy and fairness.
        \item While the authors might fear that complete honesty about limitations might be used by reviewers as grounds for rejection, a worse outcome might be that reviewers discover limitations that aren't acknowledged in the paper. The authors should use their best judgment and recognize that individual actions in favor of transparency play an important role in developing norms that preserve the integrity of the community. Reviewers will be specifically instructed to not penalize honesty concerning limitations.
    \end{itemize}

\item {\bf Theory assumptions and proofs}
    \item[] Question: For each theoretical result, does the paper provide the full set of assumptions and a complete (and correct) proof?
    \item[] Answer: \answerNA{}
    \item[] Justification: The paper is empirical and does not present theoretical results, theorems, or proofs.
    \item[] Guidelines:
    \begin{itemize}
        \item The answer \answerNA{} means that the paper does not include theoretical results.
        \item All the theorems, formulas, and proofs in the paper should be numbered and cross-referenced.
        \item All assumptions should be clearly stated or referenced in the statement of any theorems.
        \item The proofs can either appear in the main paper or the supplemental material, but if they appear in the supplemental material, the authors are encouraged to provide a short proof sketch to provide intuition.
        \item Inversely, any informal proof provided in the core of the paper should be complemented by formal proofs provided in appendix or supplemental material.
        \item Theorems and Lemmas that the proof relies upon should be properly referenced.
    \end{itemize}

\item {\bf Experimental result reproducibility}
    \item[] Question: Does the paper fully disclose all the information needed to reproduce the main experimental results of the paper to the extent that it affects the main claims and/or conclusions of the paper (regardless of whether the code and data are provided or not)?
    \item[] Answer: \answerYes{}
    \item[] Justification: Sections~3.1--3.4 specify the benchmark populations, model configurations, trace representation, intervention, scoring, statistical procedures, and run rules. Appendices~A--J provide exact question selections, trace fields and examples, coach prompts, the complete TraceCoach skill, implementation details, scoring routes, execution-attribution rules, the generic-skill ablation, the exploratory transfer setting, and asset licenses.
    \item[] Guidelines:
    \begin{itemize}
        \item The answer \answerNA{} means that the paper does not include experiments.
        \item If the paper includes experiments, a \answerNo{} answer to this question will not be perceived well by the reviewers: Making the paper reproducible is important, regardless of whether the code and data are provided or not.
        \item If the contribution is a dataset and\slash or model, the authors should describe the steps taken to make their results reproducible or verifiable.
        \item Depending on the contribution, reproducibility can be accomplished in various ways. For example, if the contribution is a novel architecture, describing the architecture fully might suffice, or if the contribution is a specific model and empirical evaluation, it may be necessary to either make it possible for others to replicate the model with the same dataset, or provide access to the model. In general. releasing code and data is often one good way to accomplish this, but reproducibility can also be provided via detailed instructions for how to replicate the results, access to a hosted model (e.g., in the case of a large language model), releasing of a model checkpoint, or other means that are appropriate to the research performed.
        \item While NeurIPS does not require releasing code, the conference does require all submissions to provide some reasonable avenue for reproducibility, which may depend on the nature of the contribution. For example
        \begin{enumerate}
            \item If the contribution is primarily a new algorithm, the paper should make it clear how to reproduce that algorithm.
            \item If the contribution is primarily a new model architecture, the paper should describe the architecture clearly and fully.
            \item If the contribution is a new model (e.g., a large language model), then there should either be a way to access this model for reproducing the results or a way to reproduce the model (e.g., with an open-source dataset or instructions for how to construct the dataset).
            \item We recognize that reproducibility may be tricky in some cases, in which case authors are welcome to describe the particular way they provide for reproducibility. In the case of closed-source models, it may be that access to the model is limited in some way (e.g., to registered users), but it should be possible for other researchers to have some path to reproducing or verifying the results.
        \end{enumerate}
    \end{itemize}

\item {\bf Open access to data and code}
    \item[] Question: Does the paper provide open access to the data and code, with sufficient instructions to faithfully reproduce the main experimental results, as described in supplemental material?
    \item[] Answer: \answerNo{}
    \item[] Justification: Section~3.4 states the intended release of the benchmarking, trace-normalization, and analysis code and release-eligible Eval1 traces. No open repository or executable reproduction package accompanies this submission.
    \item[] Guidelines:
    \begin{itemize}
        \item The answer \answerNA{} means that paper does not include experiments requiring code.
        \item Please see the NeurIPS code and data submission guidelines (\url{https://neurips.cc/public/guides/CodeSubmissionPolicy}) for more details.
        \item While we encourage the release of code and data, we understand that this might not be possible, so \answerNo{} is an acceptable answer. Papers cannot be rejected simply for not including code, unless this is central to the contribution (e.g., for a new open-source benchmark).
        \item The instructions should contain the exact command and environment needed to run to reproduce the results. See the NeurIPS code and data submission guidelines (\url{https://neurips.cc/public/guides/CodeSubmissionPolicy}) for more details.
        \item The authors should provide instructions on data access and preparation, including how to access the raw data, preprocessed data, intermediate data, and generated data, etc.
        \item The authors should provide scripts to reproduce all experimental results for the new proposed method and baselines. If only a subset of experiments are reproducible, they should state which ones are omitted from the script and why.
        \item At submission time, to preserve anonymity, the authors should release anonymized versions (if applicable).
        \item Providing as much information as possible in supplemental material (appended to the paper) is recommended, but including URLs to data and code is permitted.
    \end{itemize}

\item {\bf Experimental setting/details}
    \item[] Question: Does the paper specify all the training and test details (e.g., data splits, hyperparameters, how they were chosen, type of optimizer) necessary to understand the results?
    \item[] Answer: \answerYes{}
    \item[] Justification: Sections~3.1--3.4 specify the evaluation populations, model configurations, TraceCoach development and evaluation split, intervention, guardrails, scoring, and uncertainty estimation. Appendices~A, B, D, E, H, and I provide exact question identifiers, coach artifacts and full skills, implementation details, the generic-skill control, and the exploratory transfer setting. No model training or optimizer is used.
    \item[] Guidelines:
    \begin{itemize}
        \item The answer \answerNA{} means that the paper does not include experiments.
        \item The experimental setting should be presented in the core of the paper to a level of detail that is necessary to appreciate the results and make sense of them.
        \item The full details can be provided either with the code, in appendix, or as supplemental material.
    \end{itemize}

\item {\bf Experiment statistical significance}
    \item[] Question: Does the paper report error bars suitably and correctly defined or other appropriate information about the statistical significance of the experiments?
    \item[] Answer: \answerYes{}
    \item[] Justification: Section~3.4 defines Wilson 95\% confidence intervals for accuracy and question-level percentile-bootstrap intervals with 20,000 replicates for resource means. Paired effects resample matched questions jointly; Tables~1 and~2 and Appendix Tables~C1, H1, and I1 report the resulting intervals, and Section~5.4 states that each question was run once per condition; the intervals therefore reflect question-sampling uncertainty only, not run-to-run variability.
    \item[] Guidelines:
    \begin{itemize}
        \item The answer \answerNA{} means that the paper does not include experiments.
        \item The authors should answer \answerYes{} if the results are accompanied by error bars, confidence intervals, or statistical significance tests, at least for the experiments that support the main claims of the paper.
        \item The factors of variability that the error bars are capturing should be clearly stated (for example, train/test split, initialization, random drawing of some parameter, or overall run with given experimental conditions).
        \item The method for calculating the error bars should be explained (closed form formula, call to a library function, bootstrap, etc.)
        \item The assumptions made should be given (e.g., Normally distributed errors).
        \item It should be clear whether the error bar is the standard deviation or the standard error of the mean.
        \item It is OK to report 1-sigma error bars, but one should state it. The authors should preferably report a 2-sigma error bar than state that they have a 96\% CI, if the hypothesis of Normality of errors is not verified.
        \item For asymmetric distributions, the authors should be careful not to show in tables or figures symmetric error bars that would yield results that are out of range (e.g., negative error rates).
        \item If error bars are reported in tables or plots, the authors should explain in the text how they were calculated and reference the corresponding figures or tables in the text.
    \end{itemize}

\item {\bf Experiments compute resources}
    \item[] Question: For each experiment, does the paper provide sufficient information on the computer resources (type of compute workers, memory, time of execution) needed to reproduce the experiments?
    \item[] Answer: \answerYes{}
    \item[] Justification: Appendix~E reports the agent-execution node and memory, the separate Qwen serving node and GPU, hosted-model service routes, and uniform run guardrails. Section~3.4 specifies sequential execution in isolated workspaces, and Tables~1 and~2 and Appendix Tables~C1, H1, and I1 report mean per-question model-call, execution, and total time. Provider-side hardware for hosted services is abstracted by the corresponding API deployment.
    \item[] Guidelines:
    \begin{itemize}
        \item The answer \answerNA{} means that the paper does not include experiments.
        \item The paper should indicate the type of compute workers CPU or GPU, internal cluster, or cloud provider, including relevant memory and storage.
        \item The paper should provide the amount of compute required for each of the individual experimental runs as well as estimate the total compute.
        \item The paper should disclose whether the full research project required more compute than the experiments reported in the paper (e.g., preliminary or failed experiments that didn't make it into the paper).
    \end{itemize}

\item {\bf Code of ethics}
    \item[] Question: Does the research conducted in the paper conform, in every respect, with the NeurIPS Code of Ethics \url{https://neurips.cc/public/EthicsGuidelines}?
    \item[] Answer: \answerYes{}
    \item[] Justification: The study evaluates model and agent behavior on benchmark questions and does not involve human participants, intervention on patients, or new collection of personal data. The methods, failure handling, and limitations are disclosed.
    \item[] Guidelines:
    \begin{itemize}
        \item The answer \answerNA{} means that the authors have not reviewed the NeurIPS Code of Ethics.
        \item If the authors answer \answerNo, they should explain the special circumstances that require a deviation from the Code of Ethics.
        \item The authors should make sure to preserve anonymity (e.g., if there is a special consideration due to laws or regulations in their jurisdiction).
    \end{itemize}

\item {\bf Broader impacts}
    \item[] Question: Does the paper discuss both potential positive societal impacts and negative societal impacts of the work performed?
    \item[] Answer: \answerYes{}
    \item[] Justification: Section~5.1 discusses potential benefits from lower computational and service costs and broader access to repeated biomedical analyses, together with possible rebound effects from increased aggregate demand and unequal access associated with proprietary model or data services.
    \item[] Guidelines:
    \begin{itemize}
        \item The answer \answerNA{} means that there is no societal impact of the work performed.
        \item If the authors answer \answerNA{} or \answerNo, they should explain why their work has no societal impact or why the paper does not address societal impact.
        \item Examples of negative societal impacts include potential malicious or unintended uses (e.g., disinformation, generating fake profiles, surveillance), fairness considerations (e.g., deployment of technologies that could make decisions that unfairly impact specific groups), privacy considerations, and security considerations.
        \item The conference expects that many papers will be foundational research and not tied to particular applications, let alone deployments. However, if there is a direct path to any negative applications, the authors should point it out. For example, it is legitimate to point out that an improvement in the quality of generative models could be used to generate Deepfakes for disinformation. On the other hand, it is not needed to point out that a generic algorithm for optimizing neural networks could enable people to train models that generate Deepfakes faster.
        \item The authors should consider possible harms that could arise when the technology is being used as intended and functioning correctly, harms that could arise when the technology is being used as intended but gives incorrect results, and harms following from (intentional or unintentional) misuse of the technology.
        \item If there are negative societal impacts, the authors could also discuss possible mitigation strategies (e.g., gated release of models, providing defenses in addition to attacks, mechanisms for monitoring misuse, mechanisms to monitor how a system learns from feedback over time, improving the efficiency and accessibility of ML).
    \end{itemize}

\item {\bf Safeguards}
    \item[] Question: Does the paper describe safeguards that have been put in place for responsible release of data or models that have a high risk for misuse (e.g., pre-trained language models, image generators, or scraped datasets)?
    \item[] Answer: \answerNA{}
    \item[] Justification: The work does not release a pretrained model, image generator, scraped dataset, or other high-risk model or dataset. Its new artifacts are evaluation and trace-processing code, prompt-level skills, and release-eligible normalized benchmark traces.
    \item[] Guidelines:
    \begin{itemize}
        \item The answer \answerNA{} means that the paper poses no such risks.
        \item Released models that have a high risk for misuse or dual-use should be released with necessary safeguards to allow for controlled use of the model, for example by requiring that users adhere to usage guidelines or restrictions to access the model or implementing safety filters.
        \item Datasets that have been scraped from the Internet could pose safety risks. The authors should describe how they avoided releasing unsafe images.
        \item We recognize that providing effective safeguards is challenging, and many papers do not require this, but we encourage authors to take this into account and make a best faith effort.
    \end{itemize}

\item {\bf Licenses for existing assets}
    \item[] Question: Are the creators or original owners of assets (e.g., code, data, models), used in the paper, properly credited and are the license and terms of use explicitly mentioned and properly respected?
    \item[] Answer: \answerYes{}
    \item[] Justification: Appendix~J identifies and links the Apache-2.0 license for Biomni, Biomni's source-specific data terms and commercial-mode configuration, the MIT license for the CompBioBench runner, and the CC BY 4.0 license for the benchmark dataset. Model systems and services are credited through citations and Appendix~E, and no third-party model weights or upstream data-lake copies are redistributed.
    \item[] Guidelines:
    \begin{itemize}
        \item The answer \answerNA{} means that the paper does not use existing assets.
        \item The authors should cite the original paper that produced the code package or dataset.
        \item The authors should state which version of the asset is used and, if possible, include a URL.
        \item The name of the license (e.g., CC-BY 4.0) should be included for each asset.
        \item For scraped data from a particular source (e.g., website), the copyright and terms of service of that source should be provided.
        \item If assets are released, the license, copyright information, and terms of use in the package should be provided. For popular datasets, \url{paperswithcode.com/datasets} has curated licenses for some datasets. Their licensing guide can help determine the license of the dataset.
        \item For existing datasets that are re-packaged, both the original license and the license of the derived asset (if it has changed) should be provided.
        \item If this information is not available online, the authors are encouraged to reach out to the asset's creators.
    \end{itemize}

\item {\bf New assets}
    \item[] Question: Are new assets introduced in the paper well documented and is the documentation provided alongside the assets?
    \item[] Answer: \answerYes{}
    \item[] Justification: Appendix~B documents the normalized trace field groups, required and optional records, units, missing-value conventions, and a shortened example; Appendices~D and~H provide the complete TraceCoach and generic efficiency skills. Section~3.4 states the intended release scope.
    \item[] Guidelines:
    \begin{itemize}
        \item The answer \answerNA{} means that the paper does not release new assets.
        \item Researchers should communicate the details of the dataset\slash code\slash model as part of their submissions via structured templates. This includes details about training, license, limitations, etc.
        \item The paper should discuss whether and how consent was obtained from people whose asset is used.
        \item At submission time, remember to anonymize your assets (if applicable). You can either create an anonymized URL or include an anonymized zip file.
    \end{itemize}

\item {\bf Crowdsourcing and research with human subjects}
    \item[] Question: For crowdsourcing experiments and research with human subjects, does the paper include the full text of instructions given to participants and screenshots, if applicable, as well as details about compensation (if any)?
    \item[] Answer: \answerNA{}
    \item[] Justification: The study does not involve crowdsourcing or research with human subjects.
    \item[] Guidelines:
    \begin{itemize}
        \item The answer \answerNA{} means that the paper does not involve crowdsourcing nor research with human subjects.
        \item Including this information in the supplemental material is fine, but if the main contribution of the paper involves human subjects, then as much detail as possible should be included in the main paper.
        \item According to the NeurIPS Code of Ethics, workers involved in data collection, curation, or other labor should be paid at least the minimum wage in the country of the data collector.
    \end{itemize}

\item {\bf Institutional review board (IRB) approvals or equivalent for research with human subjects}
    \item[] Question: Does the paper describe potential risks incurred by study participants, whether such risks were disclosed to the subjects, and whether Institutional Review Board (IRB) approvals (or an equivalent approval/review based on the requirements of your country or institution) were obtained?
    \item[] Answer: \answerNA{}
    \item[] Justification: The study does not involve crowdsourcing, interaction with human participants, or collection of human-subject data; IRB review is therefore not applicable.
    \item[] Guidelines:
    \begin{itemize}
        \item The answer \answerNA{} means that the paper does not involve crowdsourcing nor research with human subjects.
        \item Depending on the country in which research is conducted, IRB approval (or equivalent) may be required for any human subjects research. If you obtained IRB approval, you should clearly state this in the paper.
        \item We recognize that the procedures for this may vary significantly between institutions and locations, and we expect authors to adhere to the NeurIPS Code of Ethics and the guidelines for their institution.
        \item For initial submissions, do not include any information that would break anonymity (if applicable), such as the institution conducting the review.
    \end{itemize}

\item {\bf Declaration of LLM usage}
    \item[] Question: Does the paper describe the usage of LLMs if it is an important, original, or non-standard component of the core methods in this research? Note that if the LLM is used only for writing, editing, or formatting purposes and does \emph{not} impact the core methodology, scientific rigor, or originality of the research, declaration is not required.
    \item[] Answer: \answerYes{}
    \item[] Justification: Sections~3.1--3.4 identify the main reasoning models, frontier coach, database helper, LLM judge, and their roles. The manuscript also includes a separate LLM-use disclosure stating that LLMs assisted with code and manuscript editing and that all outputs were author-reviewed.
    \item[] Guidelines:
    \begin{itemize}
        \item The answer \answerNA{} means that the core method development in this research does not involve LLMs as any important, original, or non-standard components.
        \item Please refer to our LLM policy in the NeurIPS handbook for what should or should not be described.
    \end{itemize}

\end{enumerate}